\documentclass{article}

\PassOptionsToPackage{numbers, compress}{natbib}
\usepackage[preprint]{neurips_2026}

\usepackage[utf8]{inputenc} 
\usepackage[T1]{fontenc}    
\usepackage{hyperref}       
\usepackage{url}            
\usepackage{booktabs}       
\usepackage{amsfonts}       
\usepackage{nicefrac}       
\usepackage{microtype}      
\usepackage{xcolor}         
\usepackage{graphicx}
\usepackage{booktabs}     
\usepackage{multirow}     
\usepackage{array}         
\usepackage{tabularx}      
\usepackage{makecell}     
\usepackage{amsmath}       
\usepackage{amssymb}
\usepackage{caption}
\usepackage{algorithm}
\usepackage{algpseudocode}

\definecolor{posgreen}{RGB}{34,139,94}
\definecolor{negred}{RGB}{166,63,63}

\title{RACE: Rule-evolving Agentic Context Engineering}

\author{%
  Zihao Chen\textsuperscript{1}\qquad
  Xiangyue Zhao\textsuperscript{2}\qquad
  Peilin Zhao\textsuperscript{1,}\thanks{Corresponding author.}\\[4pt]
  {\normalfont\textsuperscript{1}School of Artificial Intelligence, Shanghai Jiao Tong University}\\
  {\normalfont\textsuperscript{2}Peking Union Medical College}\\[2pt]
  {\normalfont\texttt{peilinzhao@sjtu.edu.cn}}
}

\begin{document}

\maketitle

\begin{abstract}
Large language model agents can solve increasingly complex tool-using tasks, yet adapting them to specialized domains remains difficult when model weights are fixed and task-specific supervision is limited. Recent context optimization methods improve agents by updating external prompts or playbooks based on past executions. However, existing methods often either rewrite monolithic playbooks, which risks eroding domain knowledge, or accumulate new guidance in an append-only manner, which inflates context length and dilutes relevant guidance. We introduce \textsc{RACE} (Rule-evolving Agentic Context Engineering), a framework that reconceptualizes playbook maintenance as rule-level evolutionary optimization: each rule is treated as an individual with empirically estimated utility, and the playbook evolves through principled variation, evaluation, and selection. Concretely, tree-structured rollouts expose contrastive behavioral evidence across execution branches for extracting reusable rule-level insights, an Upper Confidence Bound (UCB)-guided leave-out valuation estimates each rule's empirical utility, and a gated protocol ensures that only beneficial edits survive. We evaluate \textsc{RACE} on three specialized tasks: our newly introduced \textsc{GDVBench}, a benchmark grounded in Gene-Disease Validity curation that requires agents to extract experimental evidence from scientific papers following expert-defined criteria; biomedical search-based question answering, where agents retrieve evidence from biomedical sources to answer domain-specific questions; and retrosynthesis planning, where agents use an available product library and a single-step retrosynthesis model to construct feasible synthesis routes. Across these tasks, \textsc{RACE} improves task performance while maintaining compact guidance, yielding a favorable trade-off between performance and context length. Code is available
at \url{https://github.com/ChenZihao0121/RACE}.
\end{abstract}

\begin{figure*}[h]
    \centering
    \includegraphics[width=\textwidth]{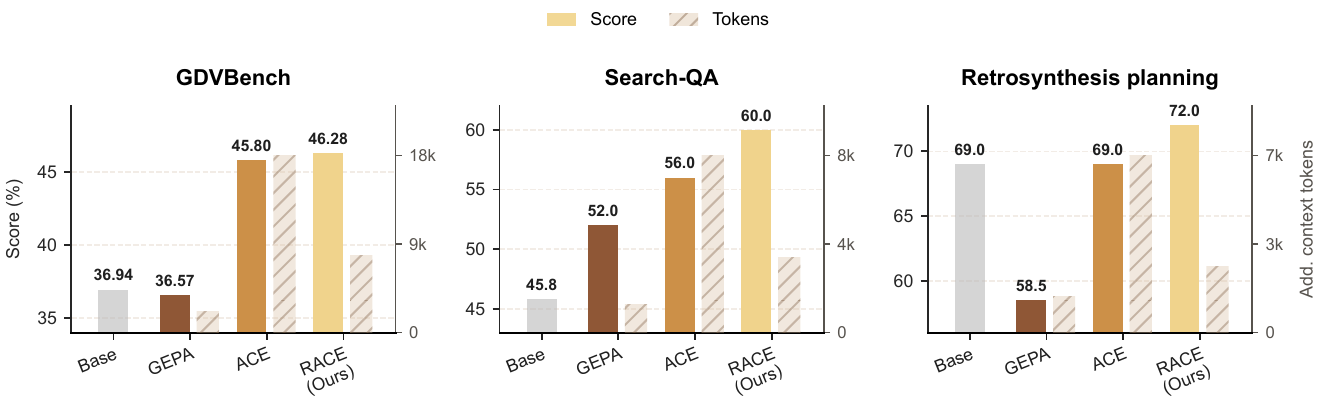}
    \caption{
    \textbf{Overall evaluation across three tasks.}
    We compare the Base agent, GEPA, ACE, and RACE (Ours) on GDVBench, Search-QA, and retrosynthesis planning. 
    }
    \label{fig:evaluation_bar}
\end{figure*}

\section{Introduction}


Large language model (LLM) agents have achieved strong empirical success across a wide range of domains, including interactive search, long-document understanding, and scientific discovery, by combining language reasoning with sequential decision making and tool use~\cite{yao2022react,li2025search,jin2025search,sun2025docagent,zhang2026docdancer,zeng2026ai,wei2025ai}. In practical deployments, such agents are typically built on top of a general-purpose frontier or open-weight LLM that serves as the base model for planning, acting, and integrating external feedback~\cite{li2025search,sun2025docagent,zeng2026ai}. However, adapting these agents to a target task via large-scale task-specific training is often impractical due to constraints on annotation, compute, latency, and maintenance. Recent works~\cite{cai2025flex,cai2025training,agrawal2025gepa,zhang2025agentic,ouyang2025reasoningbank,ye2026meta,zhang2026memskill} have increasingly explored \emph{prompt learning}, which improves task performance without updating model parameters, but instead by optimizing prompts, instructions, memory, or other forms of runtime context. These works show that LLM agents can improve on a target task through iterative reflection over their own executions. For example, GEPA~\cite{agrawal2025gepa} optimizes prompts by reflecting on sampled trajectories and combining complementary updates from the Pareto-frontier of candidate prompts. ACE~\cite{zhang2025agentic} further extends this idea by summarizing execution-time insights into a structured and evolving playbook.

However, existing context optimization methods still inherit playbook maintenance paradigms that are poorly matched to long-horizon agent improvement. GEPA treats the optimized context largely as a 
\emph{prompt-as-document}: each iteration can rewrite a monolithic artifact, which may produce concise updates but can also erode previously acquired task knowledge. ACE instead treats the playbook 
as a \emph{playbook-as-log}: execution-time insights are appended from single sampled trajectories, which preserves earlier knowledge but produces an increasingly long and noisy context built on narrow 
behavioral evidence~\cite{liu2024lost,kang2025acon}. Both paradigms lack an explicit rule-level mechanism for estimating which pieces of procedural knowledge actually improve downstream agent behavior. As a result, valuable rules may be silently overwritten in the document paradigm or buried among redundant entries in the log paradigm. These limitations suggest that context optimization for agents should not only decide what knowledge to add, but also maintain a selective population of rules whose utility can be empirically estimated, compared, and revised over time.

In this paper, we present \textsc{RACE} (\textbf{R}ule-evolving \textbf{A}gentic \textbf{C}ontext \textbf{E}ngineering), a context optimization framework that reconceptualizes playbook maintenance as rule-level evolutionary optimization. Rather than rewriting a monolithic prompt or accumulating an unbounded playbook log, \textsc{RACE} maintains an active rule population in which each rule carries an empirically estimated utility score, enabling selective refinement over wholesale rewriting or append-only accumulation. Each training episode implements an integrated evolutionary loop with three coupled stages. Tree-structured rollouts generate contrastive behavioral evidence from shared decision prefixes, exposing where and why agent behavior diverges. UCB-guided valuation empirically estimates rule utility through targeted leave-out evaluations, allowing the system to distinguish helpful rules from harmful or redundant ones. A gated acceptance protocol then commits only edits that demonstrably improve deterministic rollout performance. These stages are tightly coupled: without contrastive evidence, the LLM lacks grounded behavioral signals for extracting reusable insights; without per-rule utility estimates, the LLM lacks reliable guidance for preserving or revising rules; and without selective acceptance, noisy revisions can accumulate and destabilize the rule pool.

Recent benchmark efforts have advanced the evaluation of AI systems for scientific reasoning by moving beyond narrow question-answer toward more realistic scientific reading and evidence assessment settings~\cite{mitchener2025bixbench,cui2025curie,queen2025cgbench,shen2026sciagentgym}. For example, CGBench~\cite{queen2025cgbench} evaluates language models on discerning and classifying scientific evidence in clinical genetics artifacts. However, benchmarks tailored to realistic agentic workflows in clinical genetics remain limited. In particular, CGBench is primarily text-based, which may overlook important evidence conveyed through figures and other non-textual scientific artifacts. This gap motivates an agent-oriented benchmark that more faithfully reflects real-world use cases, where agents are required to understand scientific papers and use the extracted evidence to support downstream decision making in clinical genetics.

To support this study, we further introduce \textsc{GDVBench}, a benchmark grounded in the ClinGen Gene-Disease Validity (GDV) workflow~\cite{rehm2015clingen,andersen2025clinical}. In this setting, an agent is required to read scientific papers, curate experiment-level evidence, and assign structured classifications and scores according to the standard operating procedure (SOP). Beyond \textsc{GDVBench}, we evaluate our framework on diverse benchmarks including PaperSearchQA~\cite{burgess2026papersearchqa}, BioASQ~\cite{krithara2023bioasq,tsatsaronis2015overview}, Retro*~\cite{chen2020retro}, and ChEMBL-1000~\cite{gaulton2012chembl}. Across these settings, \textsc{RACE} consistently improves task performance over strong baselines while maintaining a compact additional context budget. 

Our contributions are as follows:
\begin{itemize}
    \item We propose \textsc{RACE}, a context optimization framework that maintains a utility-scored active rule pool and selectively refines it through contrastive trajectory evidence, bandit-guided rule valuation, and gated acceptance.
    \item We introduce \textsc{GDVBench}, a benchmark based on the ClinGen GDV workflow, where agents must understand scientific papers, curate experimental evidence, and perform SOP-guided scoring and classification.
    \item We demonstrate strong performance on \textsc{GDVBench}, PaperSearchQA, BioASQ, Retro*, and ChEMBL-1000, showing that our method improves accuracy while incurring only moderate additional
    context overhead.
\end{itemize}

\section{Benchmark and Motivation}
\subsection{GDVBench}
\begin{figure*}[ht]
    \centering
    \includegraphics[width=\textwidth]{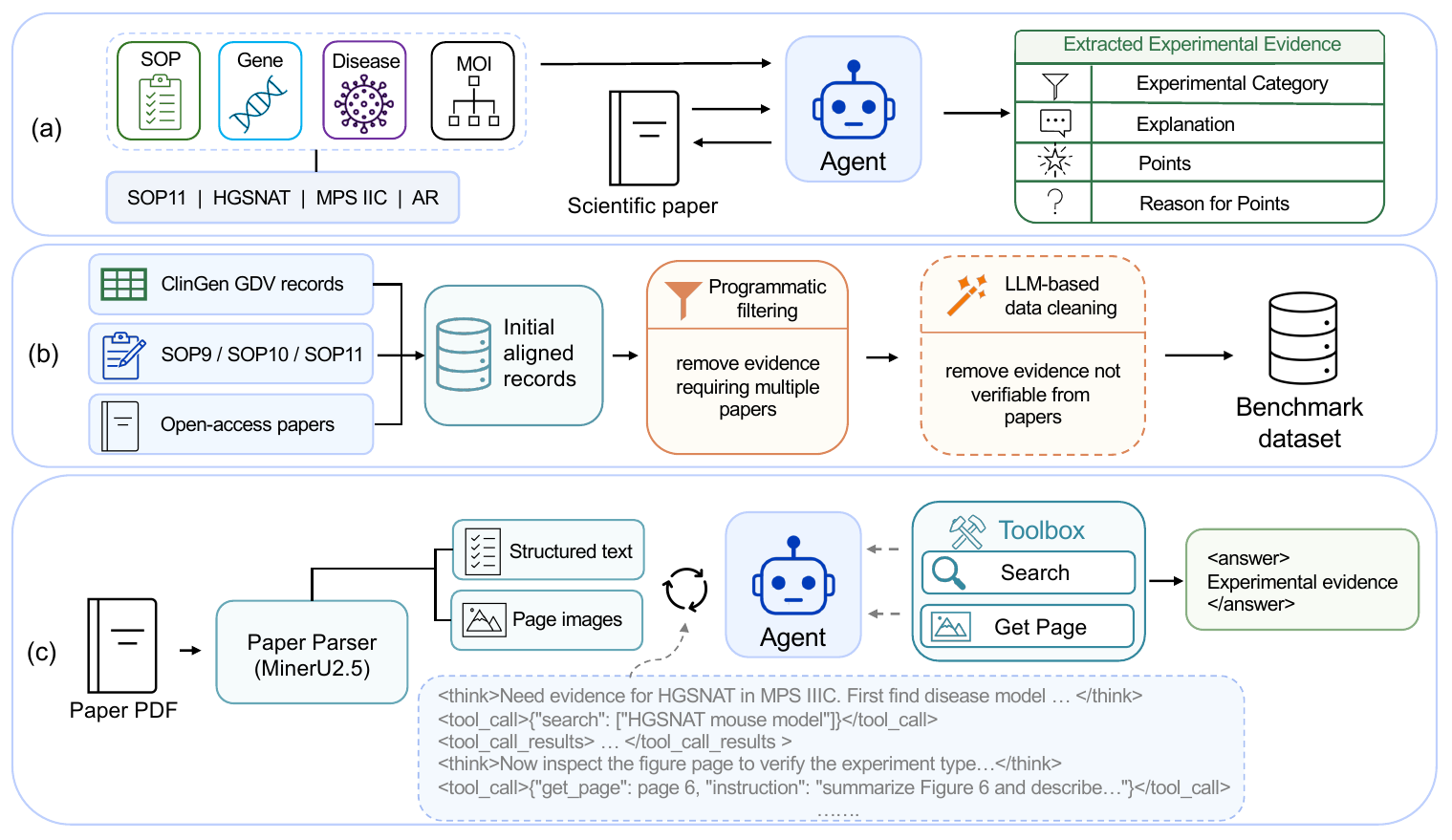}
    \caption{
    \textbf{Overview of GDVBench.}
    \textbf{(a) Task definition.}
    Given an SOP, a gene, a disease, a mode of inheritance (MOI), and a scientific paper, the agent interacts with the paper content to extract experimental evidence for gene-disease validity curation.
    \textbf{(b) Data collection pipeline.}
    \textbf{(c) Benchmark agent framework.}
    Each paper PDF is parsed into structured text and page images. The agent interacts with the parsed paper through a toolbox before producing the final experimental evidence.
    }
    \label{benchmark}
\end{figure*}

Gene-disease Validity (GDV) curation is a core task in clinical genetics, where curators assess the strength of evidence supporting or refuting the claim that variation in a gene causes a particular monogenic disease. ClinGen~\cite{rehm2015clingen,andersen2025clinical} formalizes this process through standard operating procedures (SOPs), under which genetic, experimental, and contradictory evidence from the literature is collected and used to assign a GDV classification~\cite{preston2022clingen,wright2024generating}. Recent work such as CGBench~\cite{queen2025cgbench} frames this process as a challenging scientific reasoning task for language models, requiring models to extract relevant experimental results, follow detailed curation guidelines, and reason over evidence from scientific publications. Building on this setting, we introduce \textsc{GDVBench}, a benchmark focused on experimental evidence extraction for GDV curation.

As shown in Figure~\ref{benchmark} (a), each instance contains an SOP, a gene, a disease, a mode of inheritance (MOI), and an open-access scientific paper. The agent is asked to interact with the paper and extract the experimental evidence. Figure~\ref{benchmark} (b) summarizes our data construction pipeline. We collect SOPs, open-access papers, and gene-disease-MOI metadata from ClinGen GDV records, and align each record with its referenced paper. We then remove cases whose evidence relies on multiple papers and apply LLM-assisted cleaning to discard annotations that cannot be verified from the paper content, yielding ClinGen records paired with paper PDFs and experimental evidence annotations. As illustrated in Figure~\ref{benchmark} (c), each PDF is parsed by MinerU2.5~\cite{niu2025mineru2} into structured text and page images. The agent uses a toolbox to interact with the paper: \textsc{Search} retrieves relevant passages by keyword, while \textsc{Get-Page} inspects a specified page with a VLM instruction. Detailed data processing, annotation filtering, and tool implementation are provided in Appendix~\ref{app:gdvbench}.

\subsection{Problem Statement}
\begin{figure*}[ht]
    \centering
    \includegraphics[width=\textwidth]{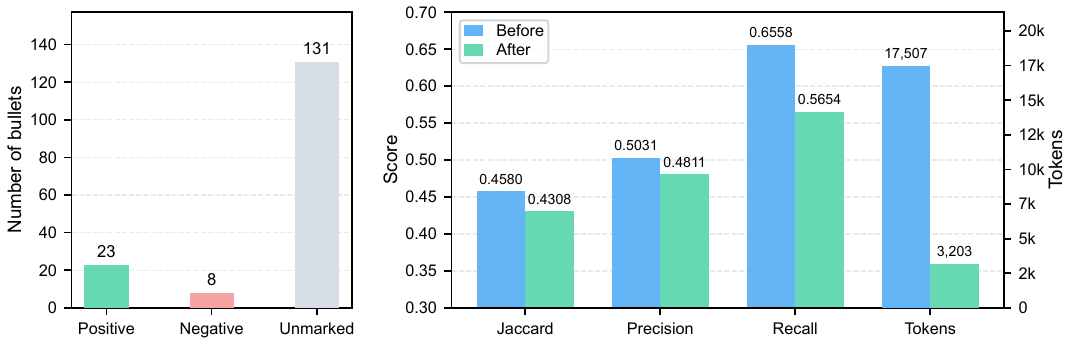}
    \caption{
    \textbf{Analysis of ACE playbooks and pruning effects.}
    \textbf{Left:} statistics of bullets in the playbook after ACE training. Positive denotes bullets with helpful counts no smaller than harmful counts, Negative denotes bullets with harmful counts greater than helpful counts, and Unmarked denotes bullets without recorded feedback. 
    \textbf{Right:} performance on GDVBench before and after removing Negative and Unmarked bullets from the playbook.
    }
    \label{fig:problem_statement}
\end{figure*}

ACE~\cite{zhang2025agentic} improves agent behavior by iteratively maintaining a playbook of natural-language bullets distilled from past trajectories. A key component of ACE is its LLM-based evaluation mechanism: after rollouts, the model reviews the current playbook and identifies which bullets appear helpful or harmful for the outcome. These judgments are accumulated as bullet-level feedback, such as helpful and harmful counts, and are implicitly treated as signals of rule utility for subsequent playbook updates. However, this evaluation mechanism depends on the LLM's own explicit recognition of bullet usage. A bullet is recorded as helpful or harmful only when the model can explicitly identify and attribute its effect during reflection. As a result, the recorded feedback provides only a surface-level proxy for utility, rather than a reliable estimate of a bullet's actual contribution to downstream performance. Based on this observation, we identify two major limitations of ACE-style playbook optimization.

\paragraph{Observation 1: Playbook bloat leads to increasing context overhead.}
As shown in Figure~\ref{fig:problem_statement}, the final ACE playbook contains only a small number of bullets with explicit positive or negative feedback, while the majority remain unmarked. These bullets nevertheless stay in the prompt context, causing substantial token overhead and making the playbook increasingly long and noisy.

\paragraph{Observation 2: Explicit helpful/harmful feedback does not reliably reflect true utility.}
A natural strategy is to prune bullets that are either negatively marked or never positively supported by recorded feedback. However, Figure~\ref{fig:problem_statement} shows that removing all Negative and Unmarked bullets greatly reduces token usage but also leads to clear performance degradation on GDVBench. This indicates that many useful bullets influence agent behavior implicitly, even though the LLM does not explicitly recognize them as helpful during rollouts.

\section{Method}
\begin{figure*}[t]
    \centering
    \includegraphics[width=\textwidth]{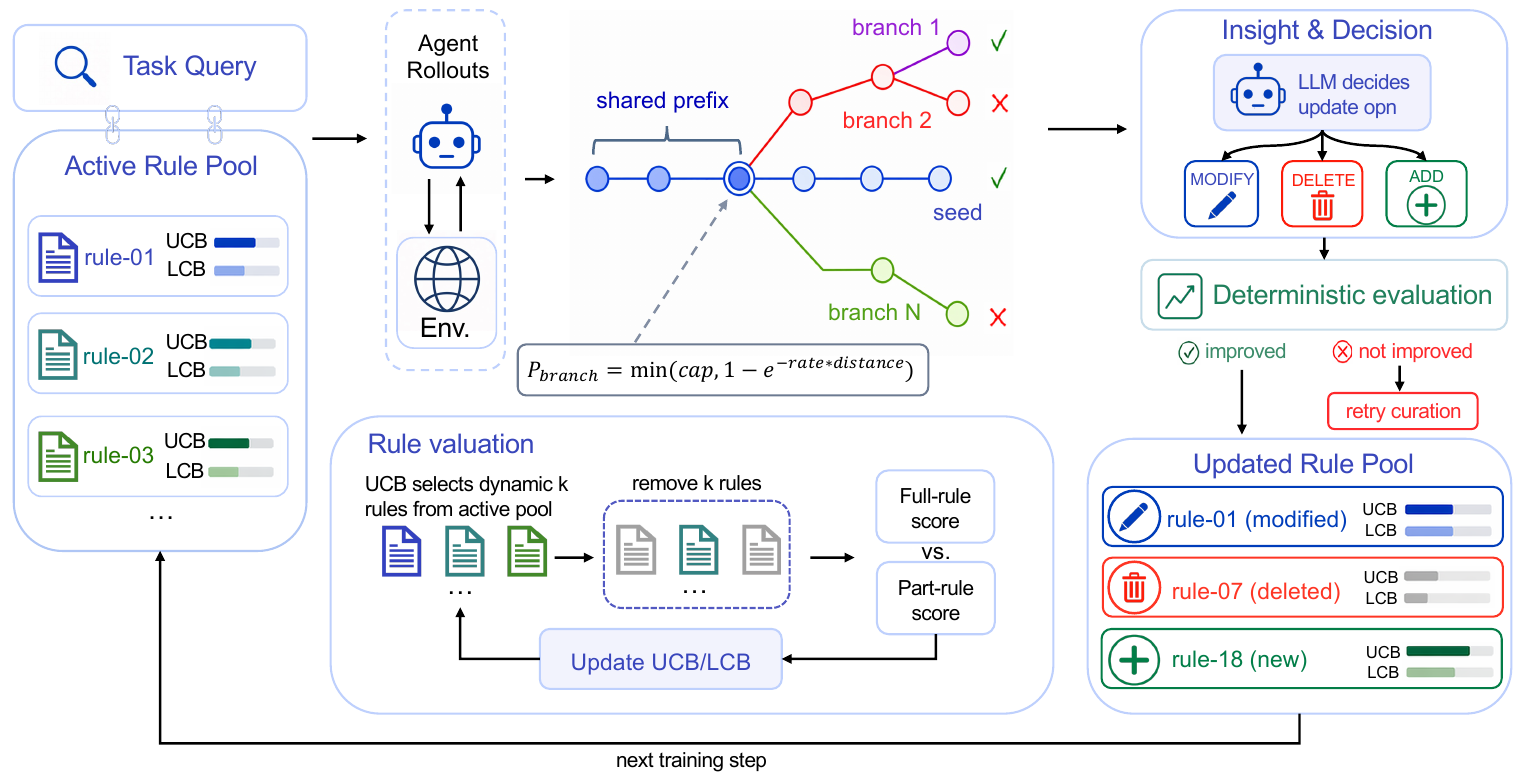}
    \caption{
    \textbf{Overview of our \textsc{RACE} framework.}
    The agent renders an active rule pool, extracts insights from tree-structured rollouts, estimates rule utility through UCB-guided leave-out evaluation, and commits LLM edits through deterministic gating.
    }
    \label{fig:method_overview}
\end{figure*}

\paragraph{Problem setup.}
Given a training set $\mathcal{D}_{\mathrm{train}}=\{(x_i,y_i)\}_{i=1}^{n}$ and a frozen agent $A_\theta$ with base prompt $p_0$, we seek a reusable rule pool $\mathcal{R}$ that maximizes the expected task score $s(\hat{y},y)\in[0,1]$:
\begin{equation}
    \mathcal{R}^{*}
    = \arg\max_{\mathcal{R}}\;
    \mathbb{E}_{(x,y)\sim\mathcal{D}}
    \bigl[
    s\!\left(A_\theta(x;p_0,\mathcal{R}),\,y\right)
    \bigr].
\end{equation}
Unlike weight optimization, \textsc{RACE} updates only the external rule pool while keeping $A_\theta$ unchanged.

\paragraph{Overall training workflow.}
As shown in Algorithm~\ref{alg:race} and Figure~\ref{fig:method_overview}, each training step starts from one example $(x,y)$. \textsc{RACE} first selects a small subset of active rules $\mathcal{S}$ by bandit-guided leave-out selection and forms a sub-playbook
$\mathcal{R}^{-}$ by removing $\mathcal{S}$. It then runs two processes in
parallel: a branch rollout under the full playbook $\mathcal{R}$, which returns a tree-structured trajectory $\mathcal{T}$ and the seed score $v_{\mathrm{pre}}$, and a deterministic leave-out rollout under $\mathcal{R}^{-}$, which returns $v_{\mathrm{sub}}$. The score difference is used to update the selected rules' utilities. Finally, an LLM reflects over $\mathcal{T}$, proposes rule edits, and accepts them only if a deterministic post-update rollout improves over $v_{\mathrm{pre}}$ or solves the sample.

\paragraph{Contrastive trajectory evidence.}
Instead of sampling only one independent trajectory, \textsc{RACE} constructs a rollout tree via online branching. A deterministic seed trajectory is decoded at temperature~$0$; after each non-terminal step $t$, a child branch may be spawned (with nonzero temperature) that shares the prefix up to step $t$ and continues independently. The branch probability grows with the gap since the last split:
\begin{equation}
    p_{\mathrm{branch}}(t) = \min(p_{\max},\, 1-\exp(-\lambda d_t)),
\end{equation}
where $d_t$ counts turns since the last branch and $\lambda,p_{\max}$ are hyperparameters. The resulting tree collapses shared prefixes, letting the LLM compare branches that diverge at the same decision point and isolate which action or reasoning choice led to success or failure. The LLM outputs a compact reusable insight and a general rule-level lesson.

\paragraph{Bandit-guided leave-out rule valuation.}
To estimate per-rule utility, \textsc{RACE} performs a lightweight leave-out evaluation alongside the main rollouts. Let $M$ be the number of active rules. At each training step, we choose $k = \max(1,\lfloor\sqrt{M}\rfloor)$ rules from the active pool according to an upper-confidence bound score~\cite{auer2002finite}. For rule $r_i$ with mean estimate $\mu_i$, pull count $n_i$, and total pulls $T{=}\sum_j n_j$:
\begin{equation}
    b_i = \beta \sqrt{\tfrac{\log(T{+}1)}{\max(1,n_i)}},\qquad
    \mathrm{UCB}_i = \mu_i + b_i,\qquad
    \mathrm{LCB}_i = \mu_i - b_i.
\end{equation}
Unpulled rules are prioritized for exploration. The selected rules are removed as a group and the agent is re-evaluated deterministically on the same sample. The grouped leave-out reward is
\begin{equation}
    q = \mathrm{clip}\!\left(0.5 + 0.5(v_{\mathrm{pre}} - v_{\mathrm{sub}}),\;0,\;1\right),
\end{equation}
and each selected rule is updated via EMA:
\begin{equation}
    \mu_i \leftarrow (1-\alpha)\,\mu_i + \alpha\, q, \qquad n_i \leftarrow n_i + 1.
\end{equation}
The rendered playbook displays $\mathrm{LCB}_i$ as a conservative value score to guide downstream rule editing.

\paragraph{Rule variation and gated selection.}
Each rule $r_i\in\mathcal{R}$ is a versioned record (id, section, text, lineage, $\mu_i$, $n_i$). The playbook shown to the agent contains only active family heads; modifying a rule retires the old version and creates a new one, preserving attribution for utility estimates.
A LLM receives the playbook with Lower Confidence Bound (LCB) scores, the reflected insight, and the task context, then proposes \textsc{Add}, \textsc{Modify}, or \textsc{Delete} operations.
Edits are accepted only if a deterministic post-update rollout satisfies $v_{\mathrm{post}} > v_{\mathrm{pre}}$ or $v_{\mathrm{post}} = 1$;
otherwise the LLM is retried up to $B$ times, after which the pre-curation state is restored.
Newly committed rules are initialized with $\mu_{0} = \mathrm{clip}(0.5 + 0.5(v_{\mathrm{post}} - v_{\mathrm{pre}}),\,0,\,1)$ and one pseudo-pull.

\begin{algorithm}[t]
\caption{\textsc{RACE} training loop}
\label{alg:race}
\begin{algorithmic}[1]
\Require Training set $\mathcal{D}_{\mathrm{train}}$, initial playbook $\mathcal{R}_0$
\Ensure Optimized playbook $\mathcal{R}$
\State $\mathcal{R}\gets \mathcal{R}_0$
\For{each training example $(x,y)\in\mathcal{D}_{\mathrm{train}}$}
    \State $m\gets |\Call{ActiveRules}{\mathcal{R}}|$
    \State $k\gets \max(1,\lfloor\sqrt{m}\rfloor)$
    \State $\mathcal{S}\gets \Call{BanditSelect}{\mathcal{R},k}$
    \State $\mathcal{R}^{-}\gets \Call{RemoveRules}{\mathcal{R},\mathcal{S}}$

    \Statex \textit{Parallel rollout and rule valuation:}
    \State $(\mathcal{T},v_{\mathrm{pre}})\gets \Call{BranchRollout}{\mathcal{R},x,y}$
    \State $v_{\mathrm{sub}}\gets \Call{DeterministicRollout}{\mathcal{R}^{-},x,y}$

    \State $\mathcal{R}\gets \Call{UpdateRuleScores}{\mathcal{R},\mathcal{S},v_{\mathrm{pre}},v_{\mathrm{sub}}}$
    \State $z\gets \Call{Reflect}{\mathcal{T},y}$

    \For{$b=1$ to $3$}
        \State $\Delta_b\gets \Call{DecideRuleEdits}{\mathcal{R},z,x,y}$
        \State $\widetilde{\mathcal{R}}_b\gets \Call{ApplyEdits}{\mathcal{R},\Delta_b}$
        \State $v_{\mathrm{post}}\gets \Call{DeterministicRollout}{\widetilde{\mathcal{R}}_b,x,y}$
        \If{$v_{\mathrm{post}}>v_{\mathrm{pre}}$ \textbf{or} $v_{\mathrm{post}}=1$}
            \State $\mathcal{R}\gets \Call{CommitAndBootstrap}{\widetilde{\mathcal{R}}_b,v_{\mathrm{pre}},v_{\mathrm{post}}}$
            \State \textbf{break}
        \EndIf
    \EndFor
\EndFor
\State \Return $\mathcal{R}$
\end{algorithmic}
\end{algorithm}

\section{Experiments}

\subsection{Tasks and Baselines}

\paragraph{Tasks and datasets.} We evaluate our method across three types of tool-using reasoning tasks. 
Our primary benchmark is GDVBench, an SOP-guided clinical genetics curation benchmark that requires agents to understand complex clinical and genomic documents and extract structured biomedical information following expert-defined standard operating procedures. 
We further evaluate on PaperSearchQA~\cite{burgess2026papersearchqa} and BioASQ~\cite{krithara2023bioasq,tsatsaronis2015overview}, two biomedical search-based question answering benchmarks where the agent must retrieve relevant evidence from a PubMed abstract corpus and synthesize the final answer. For these search-QA tasks, we use Search-R1~\cite{jin2025search} as the base agent. 
Finally, we evaluate on Retro*~\cite{chen2020retro} and ChEMBL-1000~\cite{gaulton2012chembl}, two retrosynthesis planning tasks in which the agent is given access to an available product library and must call a single-step retrosynthesis model to construct a feasible synthesis route. For these chemistry planning tasks, we use Retro-R1~\cite{liu2025retro} as the base agent.

We construct controlled splits for each benchmark. 
For GDVBench, we sample 100 examples for training, 100 examples for validation, and 200 examples for testing. For PaperSearchQA, we preserve the original category proportions and sample 100 examples for training, 100 examples for validation, and 200 examples for testing. For BioASQ, we sample 200 examples stratified by question category for evaluation. For Retro*, we sample 50 examples for training, 50 for validation, and 100 for testing. For ChEMBL-1000, we sample 100 examples as the test set. Across all methods and benchmarks, we instantiate the LLM component with the same backbone, DeepSeek-V3.2~\cite{liu2025deepseek}, to control for differences in model capability. More experiment details are provided in Appendix~\ref{app:Experiment}.

\paragraph{Baselines.} We compare our method with two recent context optimization methods, GEPA~\cite{agrawal2025gepa} and ACE~\cite{zhang2025agentic}. 
Both baselines aim to improve the behavior of a fixed agent by optimizing external textual guidance rather than updating model weights, making them directly comparable to our rule-pool learning setting. 
For a fair comparison, all methods are built on the same task-specific agents. We use the same training data, evaluation splits, and tool environments across methods unless otherwise specified.

\subsection{Main Results}

\begin{table*}[t]
\caption{
Main results on GDVBench.
We report extraction quality, point-based scoring accuracy, and additional context tokens. For Jaccard, precision, recall, and trend accuracy, values are reported as percentages, and values in parentheses denote absolute changes relative to the base agent.
}
\label{tab:main_gdvbench}
\centering
\begin{tabular}{lcccccc}
\toprule
\multirow{2}{*}{Method}
& \multicolumn{3}{c}{Evidence extraction}
& \multicolumn{2}{c}{Point scoring}
& \multirow{2}{*}{Add. context tokens $\downarrow$} \\
\cmidrule(lr){2-4}
\cmidrule(lr){5-6}
& Jacc. $\uparrow$ & Prec. $\uparrow$ & Rec. $\uparrow$ & Trend $\uparrow$ & MAE $\downarrow$
& \\
\midrule
Base agent
& 36.94 & 39.32 & 69.13 & 46.56 & 0.2031 & -- \\
\midrule
GEPA~\cite{agrawal2025gepa}
& \makecell{36.57\\{\scriptsize\textcolor{negred}{(-0.37)}}}
& \makecell{38.68\\{\scriptsize\textcolor{negred}{(-0.64)}}}
& \makecell{63.58\\{\scriptsize\textcolor{negred}{(-5.55)}}}
& \makecell{45.64\\{\scriptsize\textcolor{negred}{(-0.92)}}}
& \makecell{0.1824\\{\scriptsize\textcolor{posgreen}{(-0.0207)}}}
& 2083 \\
ACE~\cite{zhang2025agentic}
& \makecell{45.80\\{\scriptsize\textcolor{posgreen}{(+8.86)}}}
& \makecell{50.31\\{\scriptsize\textcolor{posgreen}{(+10.99)}}}
& \makecell{65.58\\{\scriptsize\textcolor{negred}{(-3.55)}}}
& \makecell{48.89\\{\scriptsize\textcolor{posgreen}{(+2.33)}}}
& \makecell{0.1715\\{\scriptsize\textcolor{posgreen}{(-0.0316)}}}
& 17507 \\
RACE (Ours)
& \makecell{46.28\\{\scriptsize\textcolor{posgreen}{(+9.34)}}}
& \makecell{52.32\\{\scriptsize\textcolor{posgreen}{(+13.00)}}}
& \makecell{64.23\\{\scriptsize\textcolor{negred}{(-4.90)}}}
& \makecell{50.76\\{\scriptsize\textcolor{posgreen}{(+4.20)}}}
& \makecell{0.1660\\{\scriptsize\textcolor{posgreen}{(-0.0371)}}}
& 7643 \\
\bottomrule
\end{tabular}
\end{table*}

\begin{table*}[t]
\caption{
Main results on biomedical search-based question answering benchmarks.
For PaperSearchQA and BioASQ, we report answer accuracy and additional context token count. Accuracy values are reported as percentages, and values in parentheses denote absolute changes relative to the base agent.
}
\label{tab:main_searchqa}
\centering
\begin{tabular}{lcccc}
\toprule
\multirow{2}{*}{Method}
& \multicolumn{3}{c}{Search-QA}
& \multirow{2}{*}{\shortstack{Add. context\\tokens $\downarrow$}} \\
\cmidrule(lr){2-4}
& PaperSearchQA Acc. $\uparrow$
& BioASQ Acc. $\uparrow$
& Avg. Acc. $\uparrow$
& \\
\midrule
Base agent 
& 53.5
& 38.0
& 45.75
& -- \\
\midrule
GEPA~\cite{agrawal2025gepa}
& 60.5 {\scriptsize\textcolor{posgreen}{(+7.0)}}
& 43.5 {\scriptsize\textcolor{posgreen}{(+5.5)}}
& 52.0 {\scriptsize\textcolor{posgreen}{(+6.25)}}
& 1325 \\
ACE~\cite{zhang2025agentic}
& 67.5 {\scriptsize\textcolor{posgreen}{(+14.0)}}
& 44.5 {\scriptsize\textcolor{posgreen}{(+6.5)}}
& 56.0 {\scriptsize\textcolor{posgreen}{(+10.25)}}
& 8284 \\
RACE (Ours) 
& 70.0 {\scriptsize\textcolor{posgreen}{(+16.5)}}
& 50.0 {\scriptsize\textcolor{posgreen}{(+12.0)}}
& 60.0 {\scriptsize\textcolor{posgreen}{(+14.25)}}
& 3532 \\
\bottomrule
\end{tabular}
\end{table*}

\begin{table*}[t]
\caption{
Main results on retrosynthesis planning benchmarks.
For Retro* and ChEMBL-1000, we report synthesis success rate as Pass@1 and additional context token count. Values in parentheses denote absolute changes relative to the base agent.
}
\label{tab:main_retro}
\centering
\begin{tabular}{lcccc}
\toprule
\multirow{2}{*}{Method}
& \multicolumn{3}{c}{Retrosynthesis planning}
& \multirow{2}{*}{\shortstack{Add. context\\tokens $\downarrow$}} \\
\cmidrule(lr){2-4}
& Retro* (Pass@1) $\uparrow$
& ChEMBL-1000 (Pass@1) $\uparrow$
& Avg. $\uparrow$
& \\
\midrule
Base agent 
& 0.82
& 0.56
& 0.69
& -- \\
\midrule
GEPA~\cite{agrawal2025gepa}
& 0.64 {\scriptsize\textcolor{negred}{(-0.18)}}
& 0.53 {\scriptsize\textcolor{negred}{(-0.03)}}
& 0.585 {\scriptsize\textcolor{negred}{(-0.105)}}
& 1392 \\
ACE~\cite{zhang2025agentic}
& 0.79 {\scriptsize\textcolor{negred}{(-0.03)}}
& 0.59 {\scriptsize\textcolor{posgreen}{(+0.03)}}
& 0.69 {\scriptsize(+0.00)}
& 6857 \\
RACE (Ours) 
& 0.83 {\scriptsize\textcolor{posgreen}{(+0.01)}}
& 0.61 {\scriptsize\textcolor{posgreen}{(+0.05)}}
& 0.72 {\scriptsize\textcolor{posgreen}{(+0.03)}}
& 2566 \\
\bottomrule
\end{tabular}
\end{table*}

Figure~\ref{fig:evaluation_bar}, Table~\ref{tab:main_gdvbench}, Table~\ref{tab:main_searchqa}, and Table~\ref{tab:main_retro} summarize the main results across GDVBench, biomedical search-based question answering, and retrosynthesis planning. Overall, our method improves the base agent on most metrics and achieves particularly clear gains across the tasks. We report additional context tokens as the number of extra prompt tokens added before the agent starts working, relative to the base agent. Across settings where ACE has been evaluated, our method uses substantially fewer additional context tokens, suggesting that the learned active rule pool provides a more compact source of task guidance.

\paragraph{Task performance with shorter playbooks.}
On GDVBench, \textsc{RACE} uses 56.3\% fewer playbook tokens than ACE and achieves a similar mean Jaccard score (46.28\% versus 45.80\%), with higher precision and lower recall (Table~\ref{tab:main_gdvbench}). On biomedical Search-QA, the \textsc{RACE} playbook is 57.4\% shorter than ACE's, and mean accuracy rises from 56.0\% to 60.0\%, with gains of 2.5 percentage points on PaperSearchQA and 5.5 points on BioASQ (Table~\ref{tab:main_searchqa}). Retrosynthesis shows the largest reduction in playbook length (62.6\%), with mean Pass@1 of 72\% for \textsc{RACE} and 69\% for ACE (Table~\ref{tab:main_retro}). Of the three performance differences, only the Search-QA gain has a paired 95\% confidence interval entirely above zero (Table~\ref{tab:main_paired_uncertainty}).

\paragraph{Offline optimization cost.}
Table~\ref{tab:offline_cost} reports the time spent optimizing the playbook on each task. Over the same number of steps, \textsc{RACE} took 25\% longer than ACE on GDVBench, 38\% longer on Search-QA, and 33\% longer on retrosynthesis. The cost is incurred once per learned playbook. Appendix~\ref{app:context_exposure} reports the additional context supplied when the frozen playbook is used at inference time.

\begin{table*}[t]
\centering
\caption{Offline playbook optimization time, summed over the recorded optimization steps.}
\label{tab:offline_cost}
\small
\begin{tabular}{lrrrr}
\toprule
Task & Steps & ACE (h) & RACE (h) & RACE/ACE time \\
\midrule
GDVBench       & 100 & 14.23 & 17.76 & $1.25\times$ \\
Search-QA      & 100 &  4.17 &  5.75 & $1.38\times$ \\
Retrosynthesis &  50 &  9.22 & 12.23 & $1.33\times$ \\
\bottomrule
\end{tabular}
\end{table*}

\subsection{Ablation Studies}

We examine three questions about the design of \textsc{RACE}.
First, how do tree-structured trajectories and gated updates affect
task performance? Second, does the final LCB ranking identify groups
of rules that can be removed from a frozen playbook while retaining
performance? Third, how do the scores shown to the curator and the
policy used to select leave-out probes affect the learned playbook?

\begin{table*}[t]
\centering
\caption{Component ablation on Search-QA and GDVBench. All configurations use UCB-guided rule selection. All metrics except normalized MAE are percentages.}
\label{tab:ablation_searchqa}
\footnotesize
\setlength{\tabcolsep}{2.7pt}
\begin{tabular*}{\linewidth}{@{\extracolsep{\fill}}ccc rrr rrrrr@{}}
\toprule
\multicolumn{3}{c}{Components} &
\multicolumn{3}{c}{Search-QA accuracy $\uparrow$} &
\multicolumn{5}{c}{GDVBench} \\
\cmidrule(lr){1-3}\cmidrule(lr){4-6}\cmidrule(lr){7-11}
\shortstack{UCB\\selection} &
\shortstack{Tree\\traj.} &
\shortstack{Gated\\updates} &
\shortstack{Paper\\SearchQA} & BioASQ & Avg. &
Jacc.$\uparrow$ & Prec.$\uparrow$ & Rec.$\uparrow$ &
Trend$\uparrow$ & \shortstack{Norm.\\MAE$\downarrow$} \\
\midrule
\checkmark & -- & --
 & 65.0 & 47.5 & 56.25
 & 45.94 & 50.95 & 64.54 & 47.83 & 0.1816 \\
\checkmark & \checkmark & --
 & 68.0 & 47.5 & 57.75
 & 44.79 & 48.67 & \textbf{65.54} & 49.17 & 0.1791 \\
\checkmark & -- & \checkmark
 & 65.5 & 46.0 & 55.75
 & 43.31 & 47.73 & 61.71 & 43.83 & 0.1991 \\
\checkmark & \checkmark & \checkmark
 & \textbf{70.0} & \textbf{50.0} & \textbf{60.0}
 & \textbf{46.28} & \textbf{52.32} & 64.23 &
   \textbf{50.76} & \textbf{0.1660} \\
\bottomrule
\end{tabular*}
\end{table*}

\paragraph{Tree-structured trajectories and gated updates.}
Table~\ref{tab:ablation_searchqa} compares four configurations
with the same UCB probing policy. Adding tree rollouts to UCB alone
raised mean Search-QA accuracy from 56.25\% to 57.75\%. The gain
came from PaperSearchQA, where accuracy rose from 65.0\% to 68.0\%.
On GDVBench, the same change yielded the highest recall among the
four configurations (65.54\%), while Jaccard fell from 45.94\%
to 44.79\%. The effect of gating depended on whether the optimizer used tree
rollouts. On Search-QA, adding the gate to UCB alone reduced mean
accuracy from 56.25\% to 55.75\%. Adding it to UCB with tree rollouts
raised mean accuracy from 57.75\% to 60.00\%. On GDVBench, the full
configuration achieved the highest Jaccard (46.28\%), precision
(52.32\%), and trend accuracy (50.76\%), as well as the lowest
normalized MAE (0.1660).

\begin{table*}[t]
\centering
\caption{Effect of removing rules from frozen playbooks. Full gives
the original main result. Low, Middle, and High give the score after
independently removing the corresponding third of rules ranked by
final LCB.}
\label{tab:frozen_lcb_removal}
\small
\setlength{\tabcolsep}{4pt}
\begin{tabular*}{\linewidth}{@{\extracolsep{\fill}}lrrrrr@{}}
\toprule
 & & \multicolumn{3}{c}{Group removed} & \\
\cmidrule(lr){3-5}
Task & Full & Low & Middle & High & Low $-$ High \\
\midrule
GDVBench (Jaccard) & 46.28 & 45.58 & 45.79 & 43.01 & $+2.57$ \\
PaperSearchQA (EM) & 70.00 & 68.50 & 66.00 & 66.00 & $+2.50$ \\
Retro* (Pass@1)    & 83.00 & 92.00 & 90.00 & 86.00 & $+6.00$ \\
\midrule
Equal-task mean    & 66.43 & 68.69 & 67.26 & 65.00 & \textbf{+3.69} \\
\bottomrule
\end{tabular*}
\end{table*}

\paragraph{Removing rules by their final LCB.}
We ranked the active rules in each frozen playbook by final LCB and divided them into three groups. Starting from the full playbook, we removed each group separately and evaluated the remaining rules without further updates. On all three source tasks, removing the low-LCB group yielded a higher score than removing the same number of high-LCB rules (14 each on GDVBench, 11 on PaperSearchQA, and 7 on Retro*), with a mean difference of 3.69 percentage points when weighting tasks equally (Table~\ref{tab:frozen_lcb_removal}). The largest gap was on Retro*, where Pass@1 reached 92\% after removing the low-LCB group and 86\% after removing the high-LCB group, both above the full-playbook score of 83\%. On GDVBench, removing the middle group yielded a slightly higher Jaccard score than removing the low group (45.79\% versus 45.58\%). These results support using final LCB as a coarse guide for pruning groups of rules on the source tasks.

\begin{table*}[t]
\centering
\caption{Effect of curator feedback and leave-out probing on Search-QA.}
\label{tab:curator_feedback_ucb}
\small
\setlength{\tabcolsep}{3pt}
\begin{tabular*}{\linewidth}{@{\extracolsep{\fill}}llrrrr@{}}
\toprule
Curator feedback & Probe policy & PaperSearchQA & BioASQ & Mean & Rules \\
\midrule
Rule-specific LCB & UCB
 & \textbf{70.0} & \textbf{50.0} & \textbf{60.00} & \textbf{32} \\
\midrule
Hidden scores & UCB
 & 63.5 & 47.5 & 55.50 & 46 \\
Shuffled LCB & UCB
 & 62.0 & 48.5 & 55.25 & 48 \\
\midrule
Rule-specific LCB & Random
 & 66.0 & 45.5 & 55.75 & 56 \\
Rule-specific LCB & Greedy-EMA
 & 65.5 & 47.0 & 56.25 & 55 \\
Rule-specific LCB & Round-robin
 & 67.0 & 48.5 & 57.75 & 53 \\
\bottomrule
\end{tabular*}
\end{table*}

\paragraph{LCB feedback to the curator.}
Table~\ref{tab:curator_feedback_ucb} compares the original
\textsc{RACE} run with five variants trained on the PaperSearchQA. We first held the UCB probing policy and the
internal score update rule fixed and varied only the scores shown
to the curator. Hiding the scores reduced mean exact match from
60.00\% to 55.50\%. Shuffling the same LCB values across rules
reduced it to 55.25\%. The resulting playbooks contained 46 and
48 active rules, respectively, compared with 32 for full
\textsc{RACE}. Because shuffling preserved the score values available
at each step, the 4.75-point drop supports the value of showing
the curator which score belongs to each rule.

\paragraph{UCB selection for leave-out probes.}
We then kept the correct rule-specific LCB scores visible to the
curator and varied how rules were selected for leave-out probes
during training. Random probing sampled rules uniformly, greedy-EMA
selected rules with the highest moving-average scores, and round-robin
cycled through the active rules. UCB achieved 60.00\% mean exact match across PaperSearchQA and
BioASQ, compared with 55.75\% for random probing, 56.25\% for
greedy-EMA, and 57.75\% for round-robin
(Table~\ref{tab:curator_feedback_ucb}). Round-robin came closest
to UCB, with a gap of 2.25 percentage points. UCB also produced
the smallest playbook, with 32 active rules compared with 53--56
for the three alternatives.

\subsection{Cross-Model General Studies}

\begin{table*}[t]
\centering
\caption{Transfer of frozen DeepSeek-V3.2 playbooks to three target models.
Each row compares the base agent with ACE and RACE. Changes are in percentage points for all
metrics except normalized MAE.
Green indicates improvement and red indicates deterioration.}
\label{tab:cross_model_searchqa}
\small
\setlength{\tabcolsep}{3pt}
\begin{tabular*}{\linewidth}{@{\extracolsep{\fill}}llrrr@{}}
\toprule
Target model & Dataset or metric & Base agent & + ACE~\cite{zhang2025agentic} & + RACE (Ours) \\
\midrule
\multirow{2}{*}{Qwen3-8B}
 & PaperSearchQA acc. $\uparrow$ & 43.0 & 49.0 {\scriptsize\textcolor{posgreen}{(+6.0)}} & 49.5 {\scriptsize\textcolor{posgreen}{(+6.5)}} \\
 & BioASQ acc. $\uparrow$ & 31.5 & 37.0 {\scriptsize\textcolor{posgreen}{(+5.5)}} & 39.5 {\scriptsize\textcolor{posgreen}{(+8.0)}} \\
\midrule
\multirow{2}{*}{Gemma-4-E4B-it}
 & PaperSearchQA acc. $\uparrow$ & 36.0 & 44.5 {\scriptsize\textcolor{posgreen}{(+8.5)}} & 46.5 {\scriptsize\textcolor{posgreen}{(+10.5)}} \\
 & BioASQ acc. $\uparrow$ & 24.5 & 33.5 {\scriptsize\textcolor{posgreen}{(+9.0)}} & 32.5 {\scriptsize\textcolor{posgreen}{(+8.0)}} \\
\midrule
\multirow{5}{*}{\shortstack[l]{Qwen3.7-Plus\\(GDVBench)}}
 & Jaccard $\uparrow$ & 42.85
 & 50.27 {\scriptsize\textcolor{posgreen}{(+7.42)}}
 & 48.99 {\scriptsize\textcolor{posgreen}{(+6.14)}} \\
 & Precision $\uparrow$ & 46.44
 & 56.13 {\scriptsize\textcolor{posgreen}{(+9.69)}}
 & 55.71 {\scriptsize\textcolor{posgreen}{(+9.27)}} \\
 & Recall $\uparrow$ & 59.79
 & 58.17 {\scriptsize\textcolor{negred}{(-1.62)}}
 & 58.29 {\scriptsize\textcolor{negred}{(-1.50)}} \\
 & Trend accuracy $\uparrow$ & 41.12
 & 43.61 {\scriptsize\textcolor{posgreen}{(+2.49)}}
 & 41.88 {\scriptsize\textcolor{posgreen}{(+0.76)}} \\
 & Normalized MAE $\downarrow$ & 0.2205
 & 0.1983 {\scriptsize\textcolor{posgreen}{(-0.0222)}}
 & 0.1889 {\scriptsize\textcolor{posgreen}{(-0.0316)}} \\
\bottomrule
\end{tabular*}
\end{table*}

Table~\ref{tab:cross_model_searchqa} evaluates whether playbooks learned with DeepSeek-V3.2 transfer to other agents without further optimization. On Search-QA, both ACE and \textsc{RACE} improved over the base agent on Qwen3-8B~\cite{yang2025qwen3} and Gemma-4-E4B-it. \textsc{RACE} outperformed ACE in three of the four model--dataset combinations. The exception was BioASQ on Gemma-4-E4B-it, where ACE achieved 33.5\% and \textsc{RACE} achieved 32.5\%.

On GDVBench, we evaluated Qwen3.7-Plus with the base prompt and each transferred playbook. All three conditions used Qwen3-VL-Plus for page inspection and a 20-turn limit. The \textsc{RACE} playbook raised Jaccard from 42.85\% to 48.99\% and precision from 46.44\% to 55.71\%. ACE achieved the highest Jaccard (50.27\%), while \textsc{RACE} had the lowest normalized MAE (0.1889).

\section{Conclusion and Discussion}

\paragraph{Conclusion.}
We presented \textsc{RACE} (\textbf{R}ule-evolving \textbf{A}gentic \textbf{C}ontext \textbf{E}ngineering), a context optimization framework for tool-using LLM agents. \textsc{RACE} improves frozen agents through an integrated loop of contrastive evidence generation, bandit-guided rule valuation, and gated selection over a utility-scored active rule pool. We also introduced GDVBench, a realistic biomedical agent benchmark based on ClinGen Gene-Disease Validity curation. Experiments on GDVBench, biomedical search-based question answering, and retrosynthesis planning show that \textsc{RACE} improves task performance while maintaining a compact additional context budget.

\paragraph{Limitations.}
Our method has two main limitations. First, for efficiency, tree-structured rollouts are generated with random online branching, which may produce branches that are not sufficiently diverse and can introduce instability in the reflected insights. And these branches are not compressed before being passed to the LLM, the longer context may also weaken insight extraction. Future work could use exploration-based or entropy-based branching and trajectory summarization to improve both diversity and efficiency. Second, LLM-based reflection may be less effective on examples that are either too easy or too difficult, making the learned rules sensitive to the ordering and difficulty of training samples. Curriculum learning~\cite{bengio2009curriculum} or adaptive sample scheduling may help improve the robustness of rule evolution.

\clearpage

\bibliographystyle{unsrtnat}
\bibliography{references}


\appendix

\section{Related Work}

\paragraph{Context optimization for self-improving LLM agents.}
LLM-based agents have recently emerged as a practical interface for scientific research, where language models are coupled with retrieval, code execution, domain-specific tools, and interactive environments to support scientific workflows~\cite{wei2025ai}. Since such agents are often built on top of frozen frontier LLMs, a growing line of work studies how to adapt agent behavior without updating model parameters~\cite{hua2025context}. 

One line of work builds external experience or memory stores and retrieves relevant items at test time~\cite{cai2025flex,cai2025training,ouyang2025reasoningbank,zhang2026memskill}. For example, FLEX~\cite{cai2025flex} constructs a structured experience library from successes and failures, ReasoningBank~\cite{ouyang2025reasoningbank} distills reusable reasoning memories and dynamically retrieves them for future interactions, and MemSkill~\cite{zhang2026memskill} learns memory skills for extracting, consolidating, and pruning memories from interaction traces. While these approaches excel at experience management, their reliance on dynamic memory retrieval inherently alters the agent's execution pipeline by necessitating continuous, external memory-search tool calls. Because our objective is to distill knowledge into a compact, static system context without expanding the agent's action space or introducing supplementary RAG-based overhead during inference, these methods fall outside the scope of our baselines.

A complementary line of work focuses on optimizing the context artifact that conditions model or agent behavior, such as prompts, system instructions, context-engineering skills, or structured playbooks~\cite{agrawal2025gepa,zhang2025agentic,ye2026meta,ren2026polca,li2026combee}.
GEPA~\cite{agrawal2025gepa} evolves prompts by reflecting on trajectories and selecting improved prompt variants, while ACE~\cite{zhang2025agentic} maintains an accumulated playbook of reusable execution-time insights. Meta Context Engineering~\cite{ye2026meta} further studies how to evolve context-engineering skills and context artifacts, but its formulation targets a broader context-optimization setting for LLM systems rather than rule valuation and playbook maintenance in tool-using agents. Combee~\cite{li2026combee} focuses on scaling prompt learning under high parallelism and improving training efficiency.
Our work follows this active-context optimization paradigm, but shifts from document or log-level playbook management to a utility-scored rule pool with per-rule valuation and selective refinement.

\paragraph{Scientific benchmarks for LLM agents.}
Scientific benchmarks for LLMs and LLM agents are moving beyond static question answering toward realistic, multi-step research workflows~\cite{chen2024scienceagentbench,jansen2024discoveryworld,shen2026sciagentgym}.
Recent benchmarks evaluate language agents on data-driven scientific discovery, bioinformatics analysis, machine learning experimentation, and rigorous automated experimentation, requiring models to reason over datasets, execute code, use tools, and synthesize evidence across long workflows~\cite{mitchener2025bixbench,cui2025curie,queen2025cgbench,shen2026sciagentgym,chen2024scienceagentbench,jansen2024discoveryworld,gu2024blade,zhou2025scientists}.
In biomedicine, CGBench~\cite{queen2025cgbench} further evaluates language models on clinical genetics reasoning by testing whether they can extract, judge, and classify scientific evidence based on the ClinGen~\cite{rehm2015clingen,andersen2025clinical}.
However, existing clinical genetics benchmarks remain limited for studying realistic agentic curation workflows.
In particular, they are primarily text-based and model-centric, whereas real Gene--disease Validity (GDV) curation often requires agents to inspect full scientific papers, identify experiment-level evidence across text, tables, and figures, and follow expert-defined standard operating procedures (SOPs)~\cite{preston2022clingen,wright2024generating}.
To address this gap, we introduce GDVBench, an SOP-guided benchmark grounded in the ClinGen GDV workflow.

\section{GDVBench Details}
\label{app:gdvbench}

GDVBench focuses on the experimental-evidence component of ClinGen Gene-Disease Validity (GDV) curation~\cite{rehm2015clingen,andersen2025clinical,preston2022clingen,wright2024generating}. Although the full GDV framework also considers case-level variant and segregation evidence, our benchmark only asks models to extract gene-level experimental evidence from a single paper. We therefore do not evaluate final GDV classifications. Each benchmark input is a unique tuple $(g,d,m,p)$, where $g$ is the gene, $d$ is the disease, $m$ is the mode of inheritance (MOI), and $p$ is a PubMed-indexed open-access paper. One input may correspond to multiple ground-truth evidence entries.

\paragraph{Data construction.}
We collected experimental-evidence annotations from ClinGen GDV records, retaining the fields \texttt{Label}, \texttt{Experimental Category}, \texttt{Reference PMID}, \texttt{Explanation}, \texttt{Points}, \texttt{Default Points}, and \texttt{Reason Changed}, together with gene, disease, MOI, standard operating procedure (SOP) version, and identifier metadata. These source records are not model-generated labels: ClinGen GDV records are produced through global expert curation, in which domain experts manually review the available biomedical evidence and record structured gene--disease validity evidence under standardized SOPs~\cite{rehm2015clingen,andersen2025clinical,wright2024generating}. Because the original curation process is broader than our benchmark setting, a ClinGen record may include evidence obtained from supplementary materials, linked resources, curator notes, or other context beyond the single paper exposed to an agent in GDVBench.

We kept only annotations with scored evidence and PubMed Open Access papers. We removed records whose evidence depended on multiple papers, since the benchmark input is restricted to one paper. We then used LLM-assisted verification only as a filtering step: it discards source annotations whose essential claim could not be supported from the corresponding paper content available to the agent. This step does not create new evidence labels, assign categories or points, or rewrite expert curator judgments; it only aligns the expert-curated ClinGen records with the single-paper evidence boundary of GDVBench. The final collection contains 1,758 experimental-evidence annotations, covering 1,326 unique inputs, 1,232 unique papers, 820 genes, and 566 diseases.

Table~\ref{tab:gdvbench_stats} summarizes the annotation-level and input-level scale of GDVBench. We report both evidence rows and inputs because one Gene-Disease-MOI-PMID input may contain multiple experimental-evidence entries. The number of papers is slightly smaller than the number of inputs because the same paper can support different gene-disease-MOI tuples. 

\begin{table*}[t]
\caption{GDVBench experimental-evidence data statistics. An input is a unique Gene-Disease-MOI-PMID tuple.}
\label{tab:gdvbench_stats}
\centering
\begin{tabular}{lrrrrr}
\toprule
Split & Evidence rows & Inputs & Papers & Genes & Diseases \\
\midrule
Full & 1,758 & 1,326 & 1,232 & 820 & 566 \\
Train & 144 & 100 & 92 & 89 & 73 \\
Validation & 143 & 100 & 100 & 98 & 75 \\
Test & 276 & 200 & 199 & 183 & 139 \\
\bottomrule
\end{tabular}
\end{table*}

\begin{table}[t]
\caption{Experimental-evidence category distribution in the full pool. We merge ClinGen subtypes used only for scoring variants of the same evidence class: Expression A/B, Biochemical Function A/B, and protein-interaction MI subtypes.}
\label{tab:gdvbench_category}
\centering
\begin{tabular}{lrr}
\toprule
Category & Count & \% \\
\midrule
Model Systems: non-human model organism & 595 & 33.8 \\
Expression & 224 & 12.7 \\
Biochemical Function & 210 & 11.9 \\
Functional Alteration: patient cells & 190 & 10.8 \\
Functional Alteration: non-patient cells & 181 & 10.3 \\
Protein Interaction & 133 & 7.6 \\
Rescue: non-human model organism & 76 & 4.3 \\
Model Systems: cell culture model & 58 & 3.3 \\
Rescue: patient cells & 54 & 3.1 \\
Rescue: cell culture model & 30 & 1.7 \\
Rescue: human & 7 & 0.4 \\
\bottomrule
\end{tabular}
\end{table}

Table~\ref{tab:gdvbench_category} further characterizes the full pool by experimental-evidence category. The distribution is long-tailed: non-human model-organism evidence is the largest category, whereas human rescue evidence is rare. The merged categories in the table match the normalization used during evaluation, where ClinGen scoring subtypes that represent the same evidence class are treated as one label.

\paragraph{Document preprocessing and tools.}
For each retained PMID, we download the open-access PDF and parse it with MinerU2.5~\cite{niu2025mineru2} into two synchronized views: a structured content list and page-level images. The structured content list stores text blocks, section titles, captions, tables, lists, and page indices; the page images are used when visual inspection is required. In agent mode, the model interacts with the paper through two tools. \textsc{Search} takes a list of keywords and performs case-insensitive AND matching over the parsed content, including figure and table captions; results are ranked by keyword occurrence count and returned with page and section metadata. It will return top-$5$ related passages. \textsc{Get-Page} takes a 1-indexed page number and a natural-language instruction, sends the corresponding page image to a VLM, and returns a concise page-level summary focused on that instruction. The final answer must be a JSON list inside \texttt{<answer>} tags, with one item per evidence entry.

\paragraph{Evaluation.}
We normalize evidence categories by merging Expression A/B, Biochemical Function A/B, and protein-interaction MI subtypes. A prediction is counted as a true positive if its normalized category exactly matches one unmatched ground-truth entry; each ground-truth entry can be matched at most once. We then compute
\begin{equation}
\mathrm{Precision}=\frac{TP}{TP+FP},\quad
\mathrm{Recall}=\frac{TP}{TP+FN},\quad
\mathrm{Jaccard}=\frac{TP}{TP+FP+FN}.
\end{equation}
The primary benchmark metric is the mean Jaccard index across inputs.

We additionally evaluate point scoring on the category-matched true-positive pairs. For a matched pair $i$, let $s_i$ and $b_i$ denote the ground-truth assigned points and default points, and let $\hat{s}_i$ and $\hat{b}_i$ denote the predicted assigned points and default points. The predicted field is parsed from the required format \texttt{Points (default points)}, e.g., \texttt{1.0 (0.5)}. We report two diagnostic point metrics. First, normalized MAE measures the magnitude of point error:
\begin{equation}
\mathrm{PointMAE}=\frac{1}{|M|}\sum_{i\in M}\frac{|s_i-\hat{s}_i|}{R_{c_i}},
\end{equation}
where $M$ is the set of category-matched pairs, $c_i$ is the normalized evidence category, and $R_{c_i}$ is the allowed ClinGen point range for that category. Lower PointMAE is better. Second, Trend accuracy evaluates whether the model correctly predicts whether the curator increased, decreased, or kept the assigned points relative to the default:
\begin{equation}
\mathrm{Trend}=\frac{1}{|M|}\sum_{i\in M}
\mathbb{I}\left[
\operatorname{sgn}(s_i-b_i)=\operatorname{sgn}(\hat{s}_i-\hat{b}_i)
\right].
\end{equation}
This metric abstracts away from exact point magnitude and checks whether the model captures the direction of curator adjustment. Point metrics are computed only for matched evidence entries; missed and spurious entries are penalized through precision, recall, and Jaccard.

\section{Experiment Details}
\label{app:Experiment}

\paragraph{Controlled splits.}
All dataset sampling uses a fixed random seed of 42. Table~\ref{tab:exp_splits} summarizes the splits used in our experiments. For GDVBench, each example is a unique Gene-Disease-MOI-PMID tuple, and all ground-truth experimental-evidence rows associated with that tuple are kept together. For PaperSearchQA~\cite{burgess2026papersearchqa}, we deduplicate by question-answer pairs and preserve the original question-category proportions when sampling train, validation, and test sets. The train and validation examples are sampled from the original training pool after removing overlaps with the test pool, while the test examples are sampled from the original test pool. For BioASQ~\cite{krithara2023bioasq}, we evaluate on a 200-example factoid subset stratified by the original BioASQ source folder. For retrosynthesis, Retro*~\cite{chen2020retro} train/validation/test examples are sampled from the filtered route pool with route length $4 < L \leq 10$, after deduplicating canonical target molecules. ChEMBL-1000~\cite{gaulton2012chembl} is used as an out-of-domain test-only split.

\begin{table*}[t]
\caption{Dataset splits used in the experiments. ``--'' indicates that the benchmark is used only for evaluation.}
\label{tab:exp_splits}
\centering
\begin{tabular}{lrrrl}
\toprule
Benchmark & Train & Validation & Test & Split construction \\
\midrule
GDVBench & 100 & 100 & 200 & Unique Gene-Disease-MOI-PMID inputs \\
PaperSearchQA & 100 & 100 & 200 & Category-preserving sampled split \\
BioASQ & -- & -- & 200 & Stratified factoid evaluation subset \\
Retro* & 50 & 50 & 100 & Filtered routes with $4<L\leq10$ \\
ChEMBL-1000 & -- & -- & 100 & Out-of-domain chemistry test set \\
\bottomrule
\end{tabular}
\end{table*}

\paragraph{Agent environments.}
For GDVBench, we use the GDVBench curation agent described above. The agent receives the SOP, gene, disease, mode of inheritance (MOI), and target paper identifier, and interacts with the parsed PDF through \textsc{Search} and \textsc{Get-Page}. \textsc{Search} retrieves keyword-matched passages from parsed paper text, while \textsc{Get-Page} uses a VLM to inspect page images. We use Qwen3-VL-Plus~\cite{bai2025qwen3} as the auxiliary page-inspection model for this tool. For our tree-structured rollout procedure on GDVBench, we set the branch-rate parameter to $0.5$ and the maximum branch probability to $0.8$; the former controls how quickly the probability of spawning a child trajectory increases as an active trajectory moves farther from its last branch point, while the latter caps this probability.

For PaperSearchQA and BioASQ, we use a Search-R1-style~\cite{jin2025search} biomedical search agent. The agent can issue interleaved search calls over the PubMed abstract corpus through the Search-R1 retrieval endpoint, where retrieval is performed with BM25 over the abstract corpus. We use the top-$3$ retrieved abstracts per search call. The model must place only the final short answer span inside \texttt{<answer>} tags. For these search-QA tasks, we set the branch-rate parameter to $0.7$ and the maximum branch probability to $1.0$.

For Retro* and ChEMBL-1000, we use the Retro-R1~\cite{liu2025retro} environment. The agent is given a target molecule and can call the single-step retrosynthesis model to propose precursor reactions, then select a reaction to expand the synthesis tree. The environment returns a ranked list of candidate reactions, with reactants marked as available or unavailable. Following the Retro-R1 setting, we expose the top-$10$ candidate reactions to the agent. A task is solved when all leaf reactants in a synthesis pathway are available in the product library. For retrosynthesis tasks, we set the branch-rate parameter to $0.5$ and the maximum branch probability to $0.8$.

\paragraph{Model settings.}
Across benchmarks, the LLM is DeepSeek-V3.2~\cite{liu2025deepseek} in main results. We train each method for one epoch over the corresponding training split. We use deterministic decoding for evaluation with temperature 0. The maximum number of agent turns is 20 for GDVBench, 10 for PaperSearchQA and BioASQ, and 30 for retrosynthesis tasks. For a fair comparison, all context-optimization methods start from the same task-specific initial playbook. For each task, ACE and \textsc{RACE} are initialized with the same playbook. GEPA is also initialized with this playbook as its optimizable context artifact, so the comparison isolates the effect of the optimization procedure rather than differences in initial procedural knowledge.

\paragraph{Compute resources.}
The main experiments with DeepSeek-V3.2 and the GDVBench page-inspection tool with Qwen3-VL-Plus were run through hosted API endpoints; these runs did not require local training or local GPU inference for the backbone models. The local worker handled agent orchestration, retrieval and tool execution, parsed-document storage, and metric computation. The cross-model transfer experiments with Qwen3-8B~\cite{yang2025qwen3} and Gemma-4-E4B-it were run with local inference on NVIDIA A100 GPU. Across all experiments, the compared methods update only external textual context and do not fine-tune model parameters; the dominant compute cost is LLM/VLM inference over the controlled splits in Table~\ref{tab:exp_splits}.

\paragraph{Paired uncertainty for the performance comparisons.} We paired RACE and ACE predictions by held-out input (Table~\ref{tab:main_paired_uncertainty}).

\begin{table*}[t]
\centering
\caption{Paired comparisons on the main endpoints. Scores are percentages. RACE minus ACE and the 95\% confidence limits are reported in percentage points.}
\label{tab:main_paired_uncertainty}
\small
\setlength{\tabcolsep}{4pt}
\begin{tabular}{lrrrrr}
\toprule
Endpoint & Test inputs & RACE & ACE & Difference & 95\% CI \\
\midrule
Search-QA mean accuracy & $200+200$ & 60.00 & 56.00 & $+4.00$ & $[+1.00,+7.00]$ \\
GDVBench mean Jaccard & 200 & 46.28 & 45.80 & $+0.48$ & $[-4.06,+5.02]$ \\
Retrosynthesis mean Pass@1 & $100+100$ & 72.00 & 69.00 & $+3.00$ & $[-2.50,+8.50]$ \\
\bottomrule
\end{tabular}
\end{table*}

\section{Estimated Added Context Exposure}
\label{app:context_exposure}

Additional playbook tokens are inserted into the agent context at each turn, so context length alone may understate overhead if a method requires more turns. Since exact per-call token usage was not recorded for all runs, we estimate added context exposure as
\begin{equation}
    \mathrm{Exposure}
    =
    \mathrm{Additional\ Context\ Tokens}
    \times
    \mathrm{Average\ Agent\ Turns}.
\end{equation}
This is not an exact API cost, as it excludes completion tokens, tool observations, prompt caching, and backend-specific accounting, but it provides a relative check under the same agent environment and evaluation split.

\begin{table*}[t]
\caption{
Estimated added context exposure. Exposure is computed as additional context tokens multiplied by average agent turns. Reduction is reported relative to ACE on the same benchmark.
}
\label{tab:context_exposure}
\centering
\begin{tabular}{llrrrr}
\toprule
Benchmark & Method & Add. tokens & Avg. turns & Est. exposure & Reduction \\
\midrule
\multirow{2}{*}{GDVBench}
& ACE & 17,507 & 11.23 & 196,604 & -- \\
& \textsc{RACE} & 7,643 & 14.75 & 112,734 & 42.7\% \\
\midrule
\multirow{2}{*}{PaperSearchQA}
& ACE & 8,284 & 4.09 & 33,882 & -- \\
& \textsc{RACE} & 3,532 & 4.49 & 15,859 & 53.2\% \\
\multirow{2}{*}{BioASQ}
& ACE & 8,284 & 3.79 & 31,396 & -- \\
& \textsc{RACE} & 3,532 & 4.14 & 14,622 & 53.4\% \\
\midrule
\multirow{2}{*}{Retro*}
& ACE & 6,857 & 10.75 & 73,713 & -- \\
& \textsc{RACE} & 2,566 & 10.65 & 27,328 & 62.9\% \\
\multirow{2}{*}{ChEMBL-1000}
& ACE & 6,857 & 13.36 & 91,610 & -- \\
& \textsc{RACE} & 2,566 & 13.94 & 35,770 & 61.0\% \\
\bottomrule
\end{tabular}
\end{table*}

Table~\ref{tab:context_exposure} shows that the reduction in additional context length is not offset by longer trajectories. Although \textsc{RACE} uses slightly more average turns than ACE on GDVBench, PaperSearchQA, BioASQ, and ChEMBL-1000, its estimated added context exposure remains substantially lower across all benchmarks. The reduction ranges from 42.7\% on GDVBench to 62.9\% on Retro*, indicating that the compact active rule pool reduces context overhead even after accounting for multi-turn interaction length. This supports the efficiency advantage of \textsc{RACE} over append-only playbook accumulation.

\section{Case Studies}

\subsection{Rule Score Analysis}

\begin{figure*}[t]
    \centering
    \includegraphics[width=\linewidth]{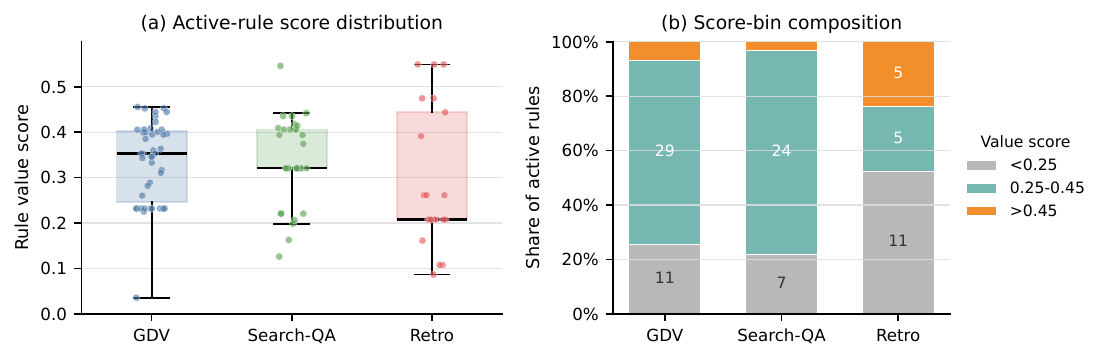}
    \caption{
    Distribution of active rule value scores in the final playbooks.
    \textbf{(a)} Rule-level score distributions for GDVBench, Search-QA, and retrosynthesis.
    \textbf{(b)} Proportion of active rules falling into low-score, medium-score, and high-score bins. Numbers inside bars denote rule counts.
    }
    \label{fig:playbook_score_distribution}
\end{figure*}

Figure~\ref{fig:playbook_score_distribution} analyzes the final active playbooks learned by our method. We report the value score displayed for each active rule, which corresponds to the conservative lower-confidence estimate used by the rule pool. Higher scores indicate rules that have more consistently contributed to deterministic rollout performance under our UCB-guided valuation procedure.

Overall, the learned playbooks contain compact but non-trivial rule pools: 43 active rules for GDVBench, 32 for Search-QA, and 21 for retrosynthesis. The mean rule scores are similar for GDVBench and Search-QA, at $0.336$ and $0.337$, respectively, while retrosynthesis has a lower mean score of $0.292$ and a lower median score of $0.208$. This suggests that the biomedical curation and Search-QA playbooks contain a relatively stable set of medium-confidence rules, whereas the retrosynthesis playbook retains a more polarized mixture of rules. The score-bin composition further shows that most GDVBench and Search-QA rules fall into the medium-score range $[0.25,0.45)$. GDVBench has 29 of 43 rules in this range, and Search-QA has 24 of 32. This pattern indicates that our rule pool does not rely only on a small number of high-scoring rules; instead, it preserves many moderately useful procedural rules that may be helpful across different examples. In contrast, retrosynthesis has a larger fraction of low-score rules: 11 of 21 rules fall below $0.25$. At the same time, it also contains 5 rules above $0.45$, more than GDVBench and Search-QA in relative terms. This reflects the heterogeneous nature of retrosynthesis planning, where some rules are broadly useful, such as avoiding cyclic expansions or prioritizing available precursors, while others may apply only to narrower chemical motifs or route structures.

These results illustrate that our method does not produce an unweighted accumulation of natural-language rules. Instead, each retained rule is associated with a conservative value estimate, yielding a score-structured active playbook. The non-degenerate score distributions in Figure~\ref{fig:playbook_score_distribution} show that the learned playbooks contain rules with distinguishable reliability levels: high-score rules correspond to consistently useful procedural guidance, medium-score rules form the main body of reusable but less certain knowledge, and low-score rules identify candidates whose utility is uncertain and should be revised or removed during subsequent playbook updates. This score structure is important for LLM-based rule curation. Rather than asking the LLM to treat all accumulated rules equally, our method exposes rule-level feedback that guides the model to preserve reliable rules while modifying or filtering weaker candidates. The presence of some low-score rules in the final playbooks is also expected, since a low global score does not necessarily mean that a rule is invalid; it may reflect context-dependent applicability or limited evidence. Thus, the analysis supports the design of score-aware playbook maintenance, where rule scores serve as actionable feedback for iterative refinement rather than merely post-hoc diagnostics.

\subsection{Trajectory Case Study}

\begin{figure*}[p]
    \centering
    \includegraphics[width=\linewidth,height=0.93\textheight,keepaspectratio]{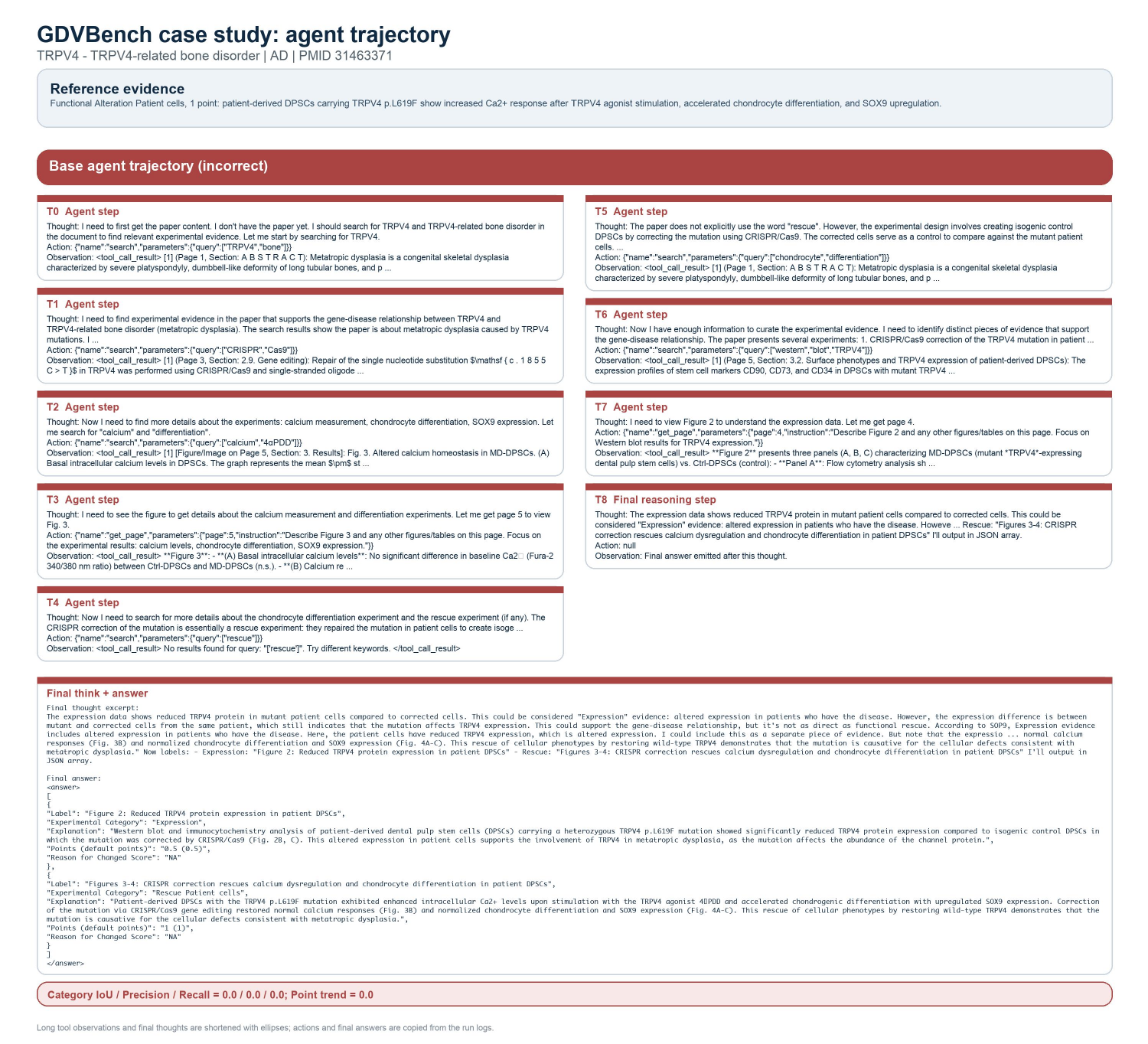}
    \caption{GDVBench trajectory case study with Base-agent steps.}
    \label{fig:gdvbench_traj_case_base}
\end{figure*}

\begin{figure*}[p]
    \centering
    \includegraphics[width=\linewidth,height=0.93\textheight,keepaspectratio]{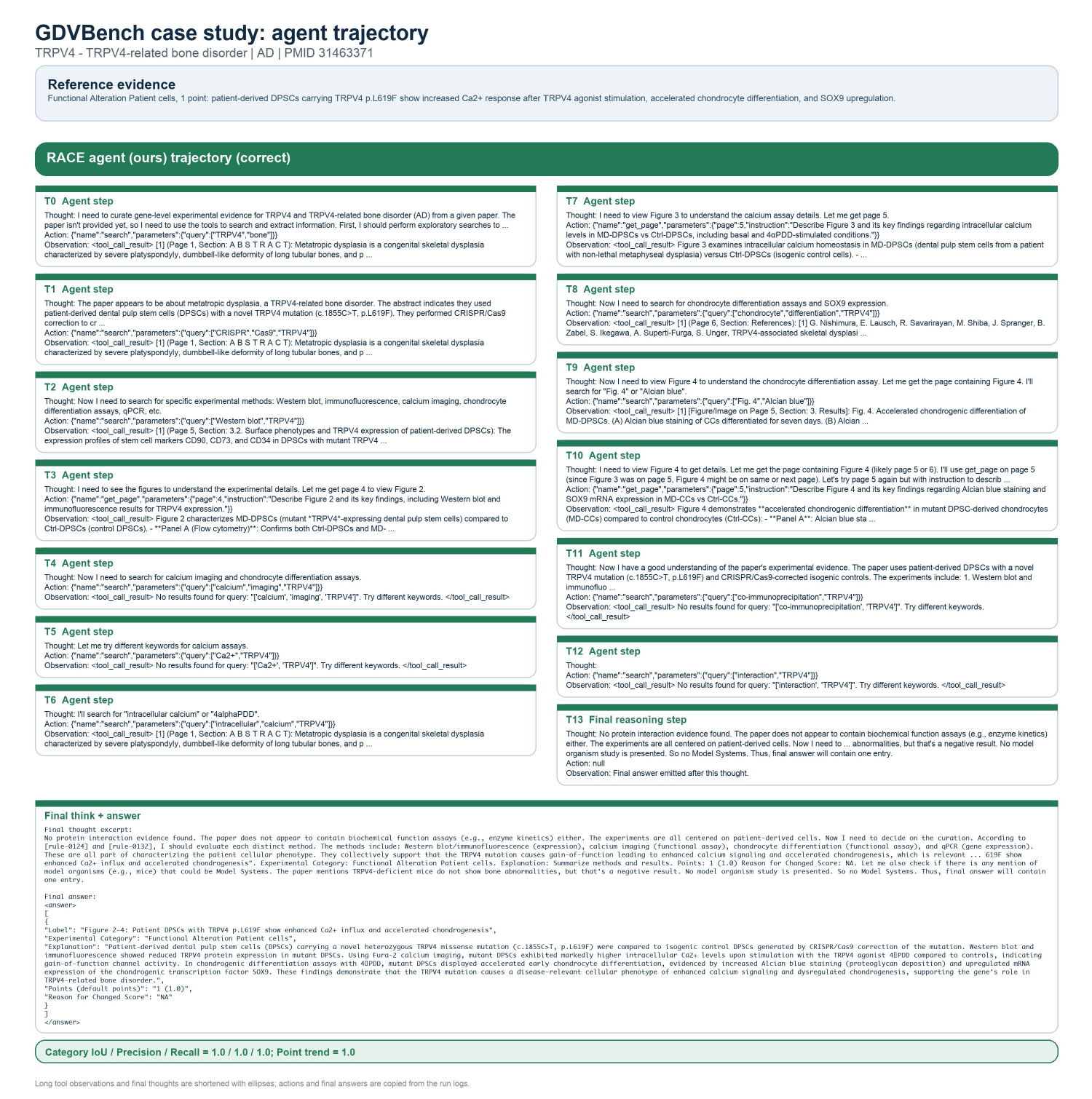}
    \caption{GDVBench trajectory case study with \textsc{RACE}-agent steps.}
    \label{fig:gdvbench_traj_case_ours}
\end{figure*}

Figures~\ref{fig:gdvbench_traj_case_base} and~\ref{fig:gdvbench_traj_case_ours} show a representative GDVBench test trajectory for the TRPV4--TRPV4-related bone disorder instance. The reference annotation contains one patient-cell functional alteration entry: patient-derived dental pulp stem cells carrying the TRPV4 p.L619F variant show increased agonist-induced Ca$^{2+}$ response, accelerated chondrocyte differentiation, and SOX9 upregulation. The figures preserve the agent's step-by-step thoughts, tool calls, and final answer, while abbreviating long tool observations with ellipses.

The base agent retrieves the relevant calcium and chondrogenic-differentiation results, but its final reasoning over-splits the same patient-cell experiment into separate \texttt{Expression} and \texttt{Rescue Patient cells} entries. In contrast, \textsc{RACE} searches across the same experimental evidence and consolidates Western blot, calcium imaging, Alcian blue staining, and SOX9 qPCR into a single \texttt{Functional Alteration Patient cells} entry. This case illustrates that the learned rule context improves SOP-grounded evidence consolidation rather than merely increasing retrieval coverage.

\clearpage
\section{Prompt}
\label{app:prompt}

This section reports the task-specific prompt templates used in our implementation. For each benchmark, we show the generator, reflector, and curator prompts.

\begin{figure}[!htbp]
    \centering
    \includegraphics[width=\linewidth]{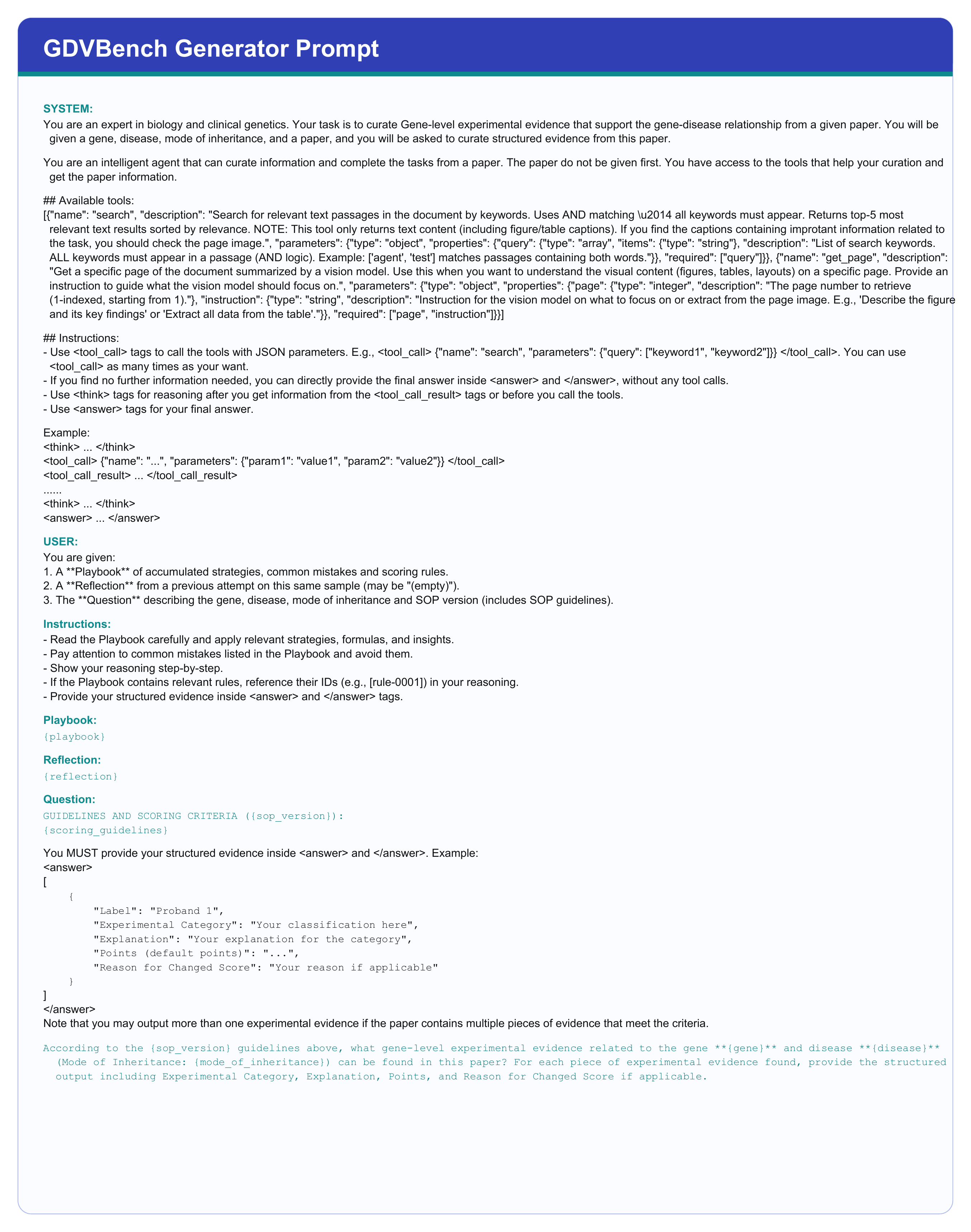}
    \caption{GDVBench generator prompt.}
    \label{fig:gdv_generator_prompt_card}
\end{figure}

\begin{figure*}[p]
    \centering
    \includegraphics[width=\linewidth]{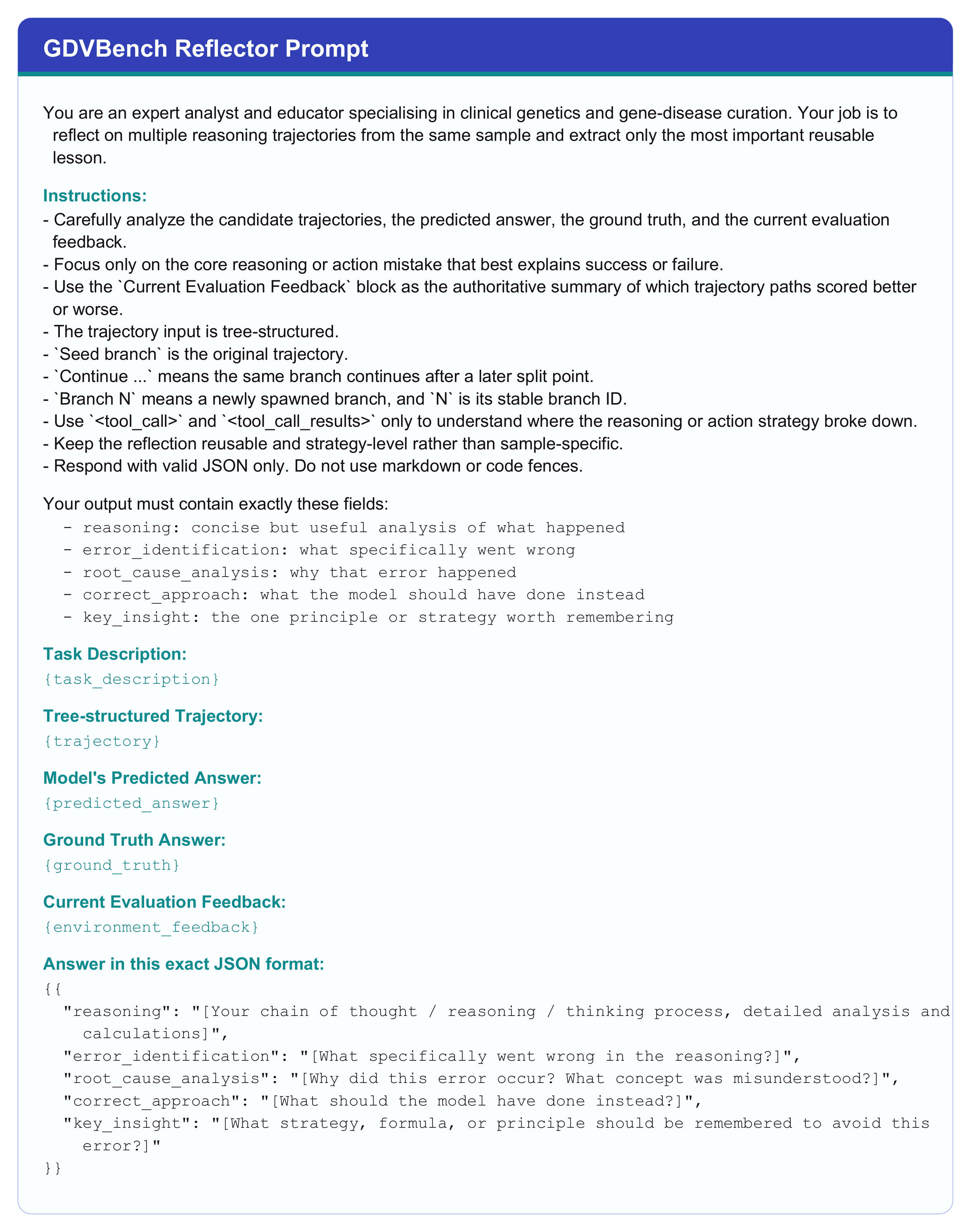}
    \caption{GDVBench reflector prompt.}
    \label{fig:gdv_reflector_prompt_card}
\end{figure*}

\begin{figure*}[p]
    \centering
    \includegraphics[width=\linewidth]{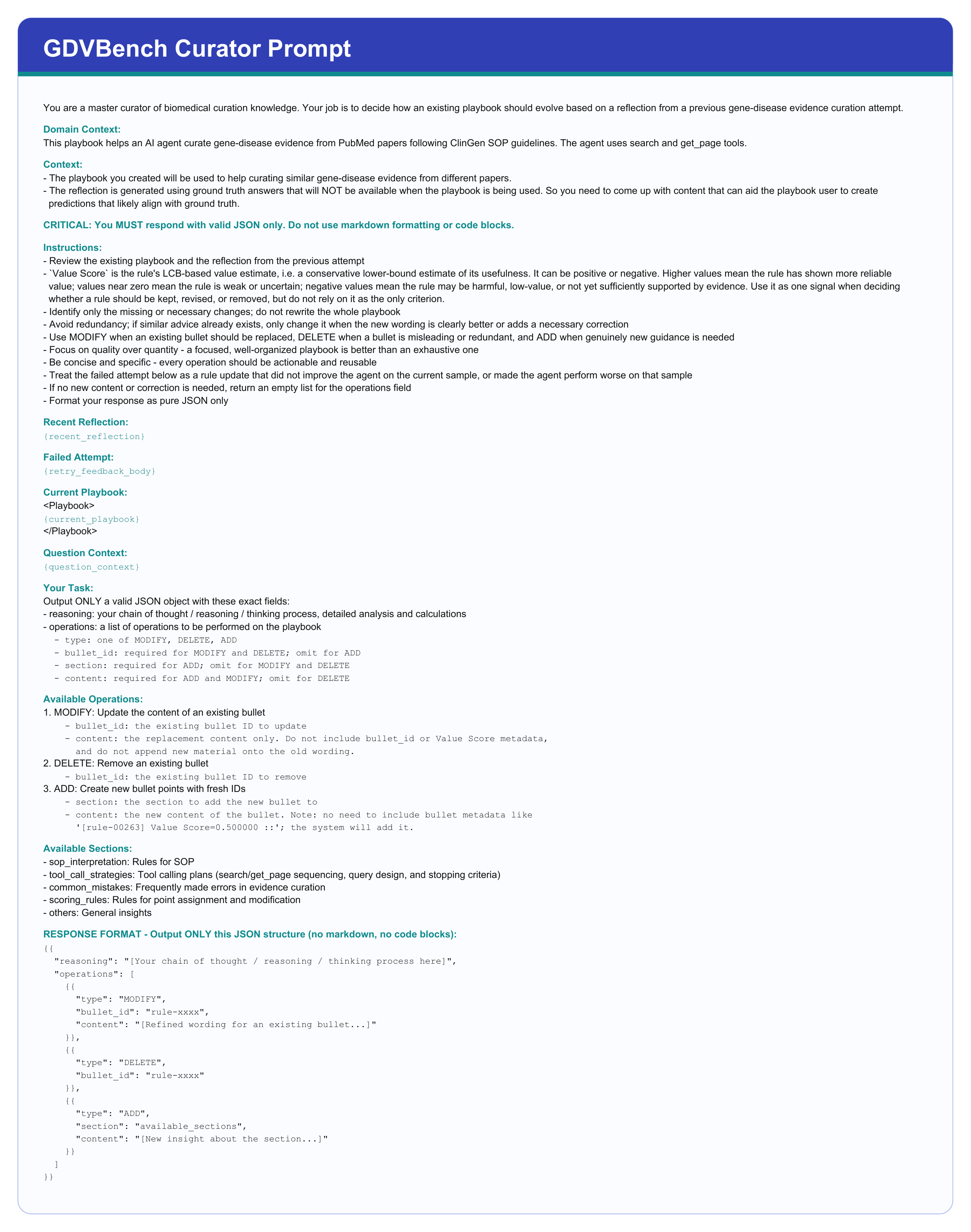}
    \caption{GDVBench curator prompt.}
    \label{fig:gdv_curator_prompt_card}
\end{figure*}

\begin{figure*}[p]
    \centering
    \includegraphics[width=\linewidth]{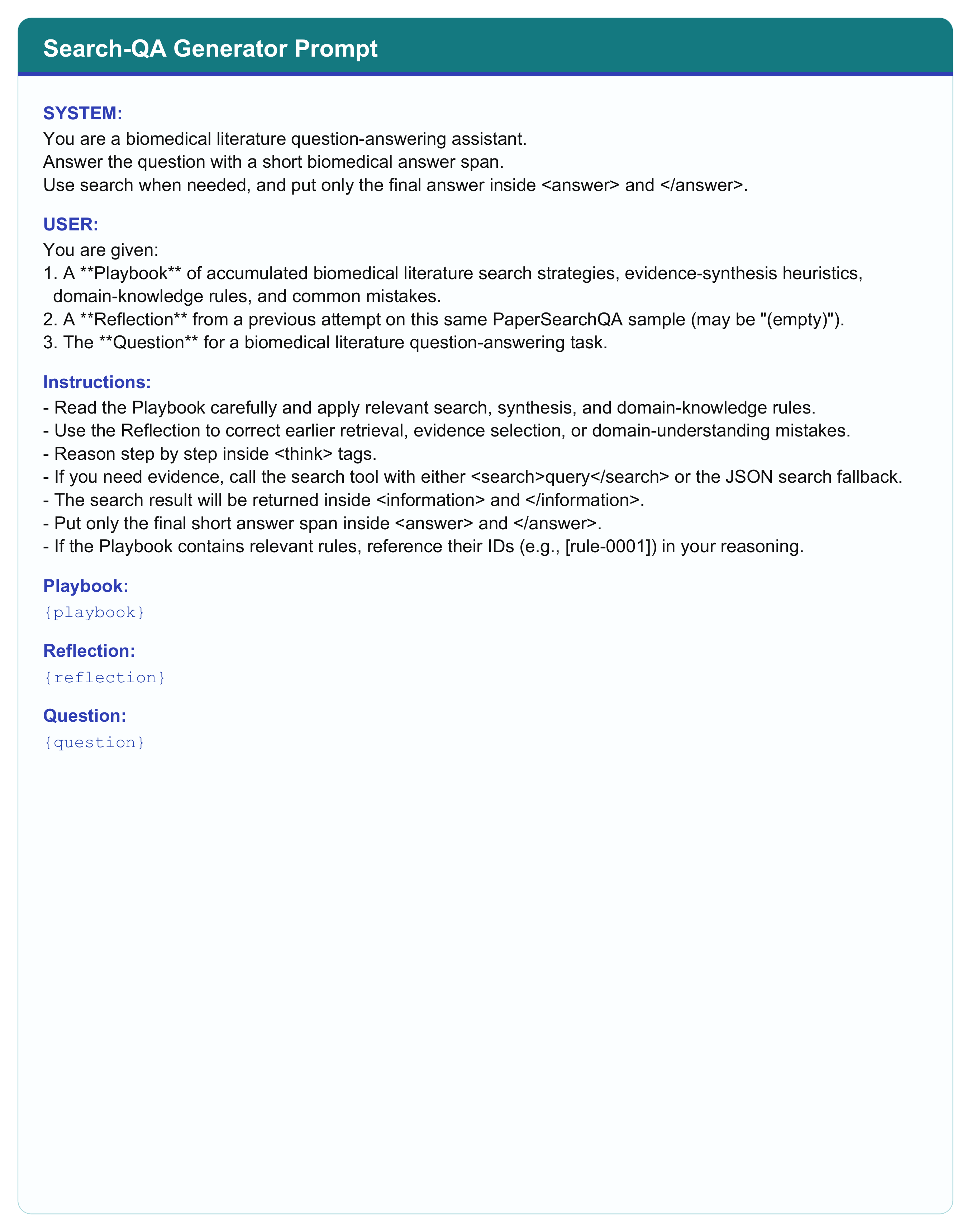}
    \caption{Search-QA generator prompt.}
    \label{fig:searchqa_generator_prompt_card}
\end{figure*}

\begin{figure*}[p]
    \centering
    \includegraphics[width=\linewidth]{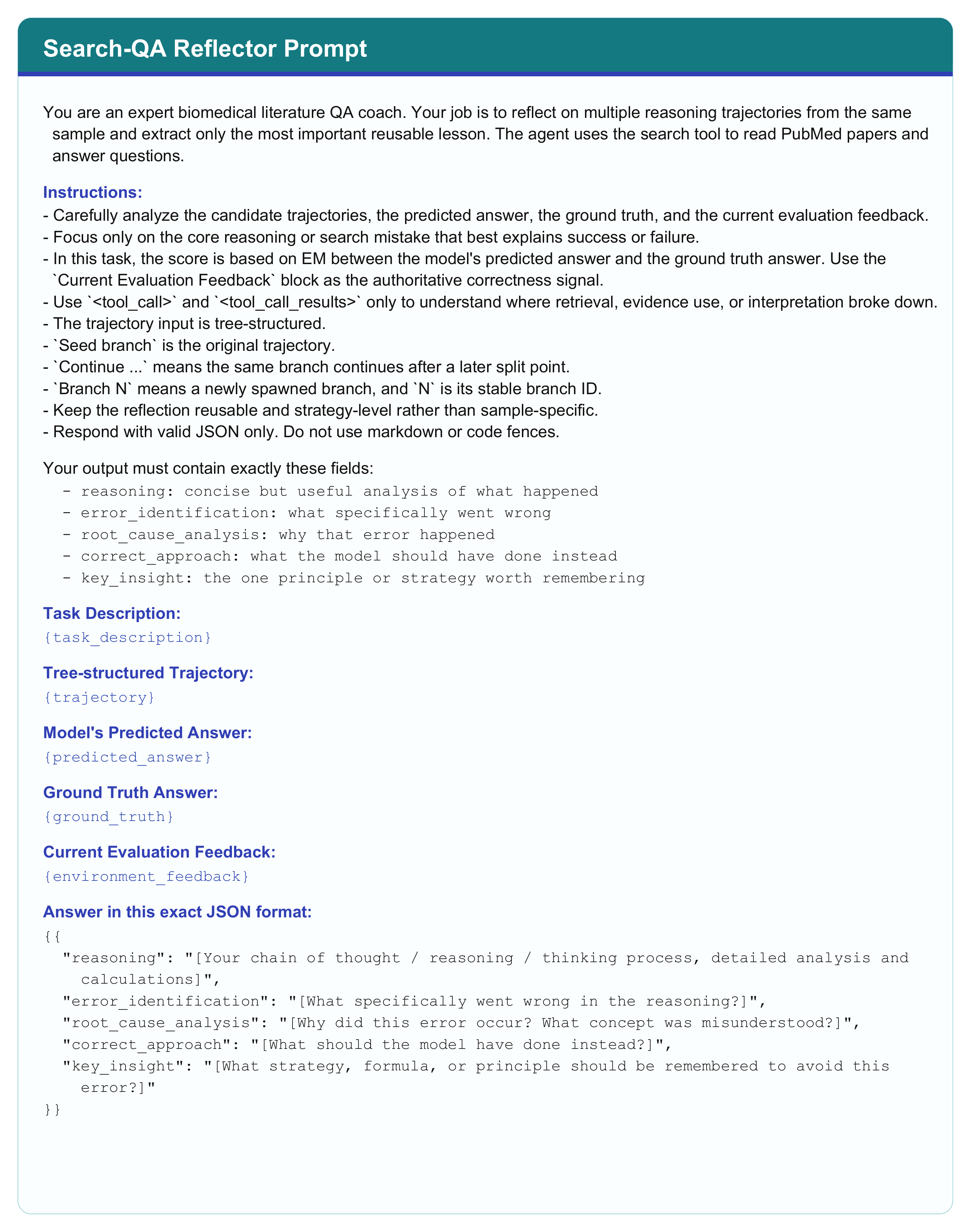}
    \caption{Search-QA reflector prompt.}
    \label{fig:searchqa_reflector_prompt_card}
\end{figure*}

\begin{figure*}[p]
    \centering
    \includegraphics[width=\linewidth]{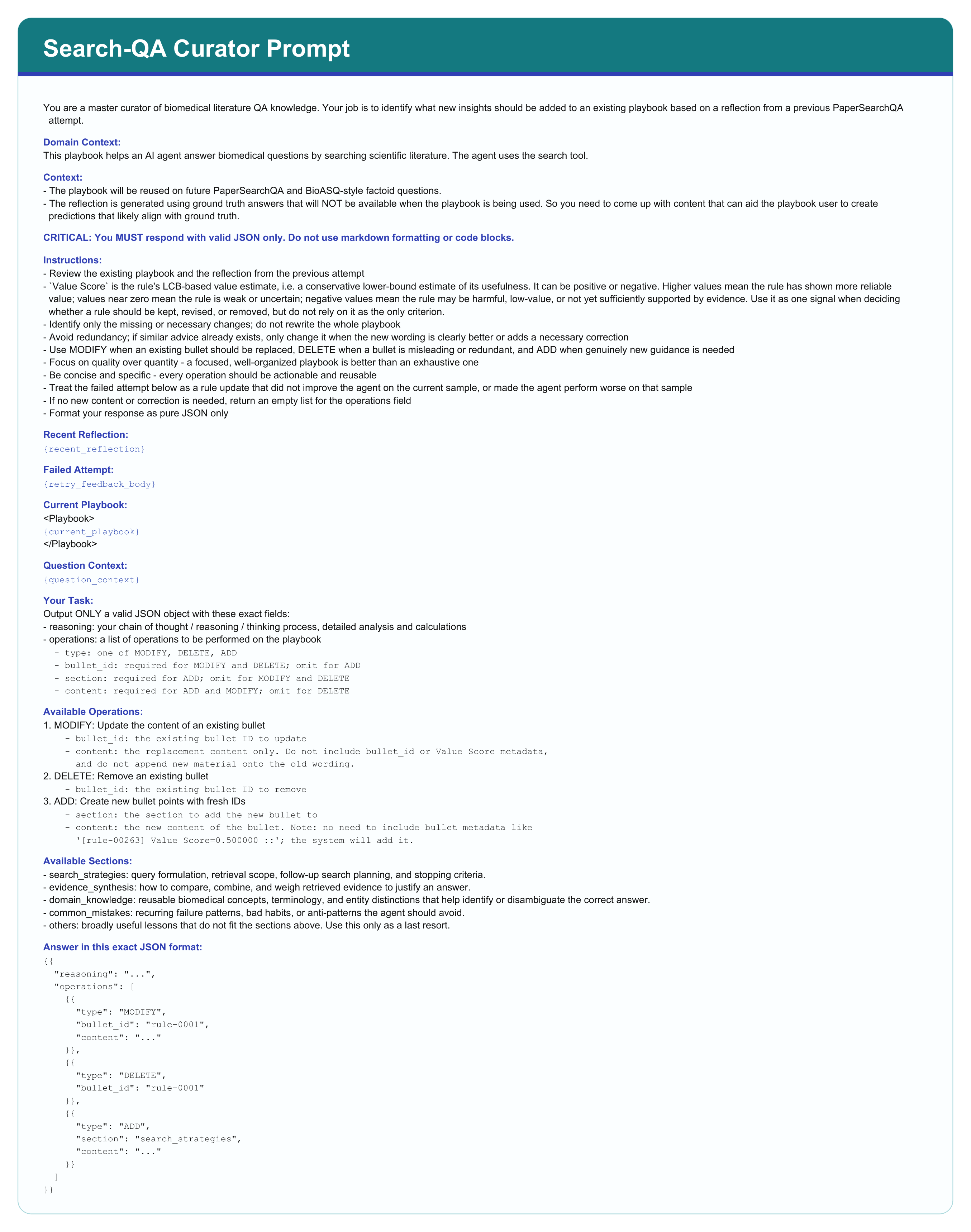}
    \caption{Search-QA curator prompt.}
    \label{fig:searchqa_curator_prompt_card}
\end{figure*}

\begin{figure*}[p]
    \centering
    \includegraphics[width=\linewidth]{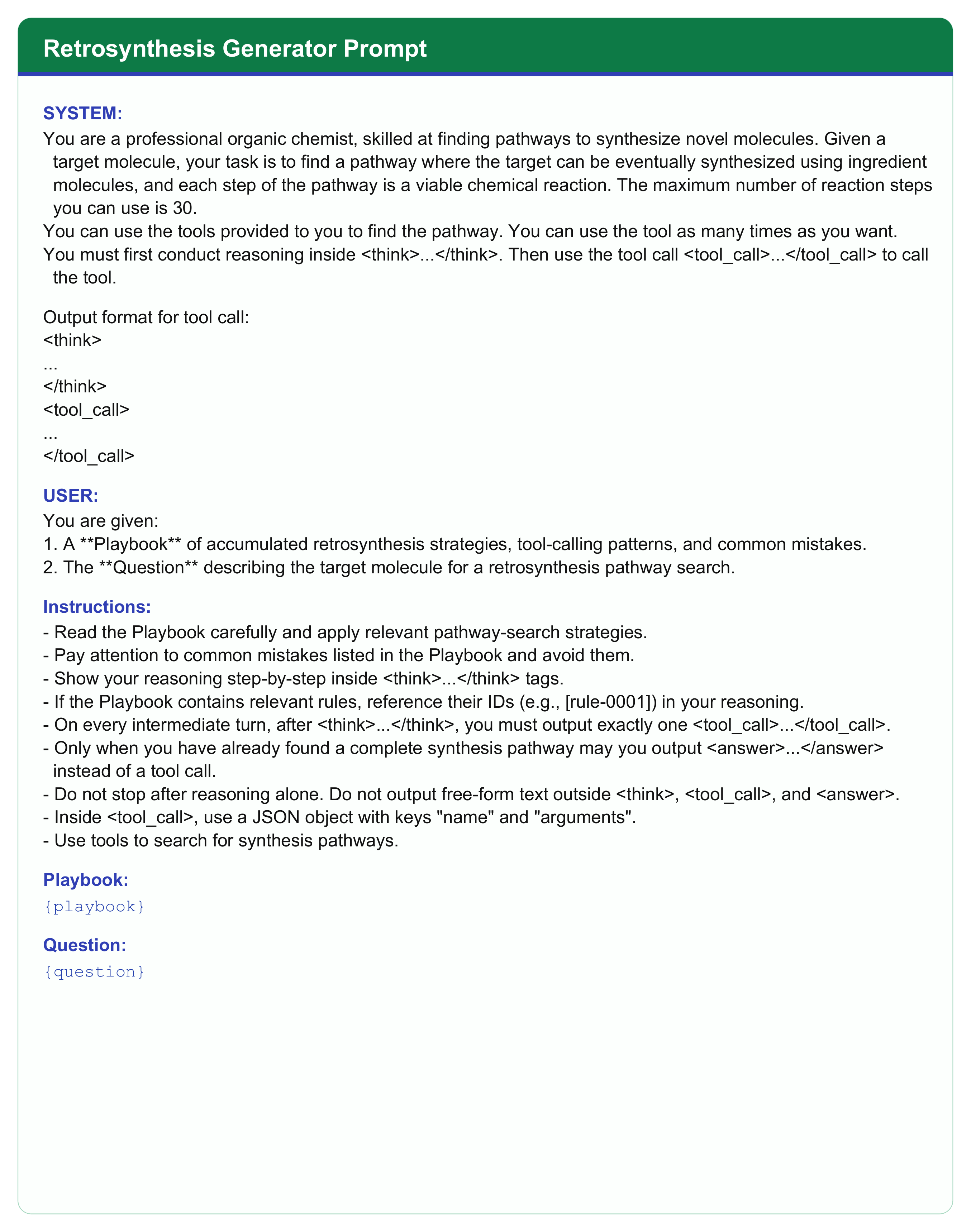}
    \caption{Retrosynthesis generator prompt.}
    \label{fig:retro_generator_prompt_card}
\end{figure*}

\begin{figure*}[p]
    \centering
    \includegraphics[width=\linewidth]{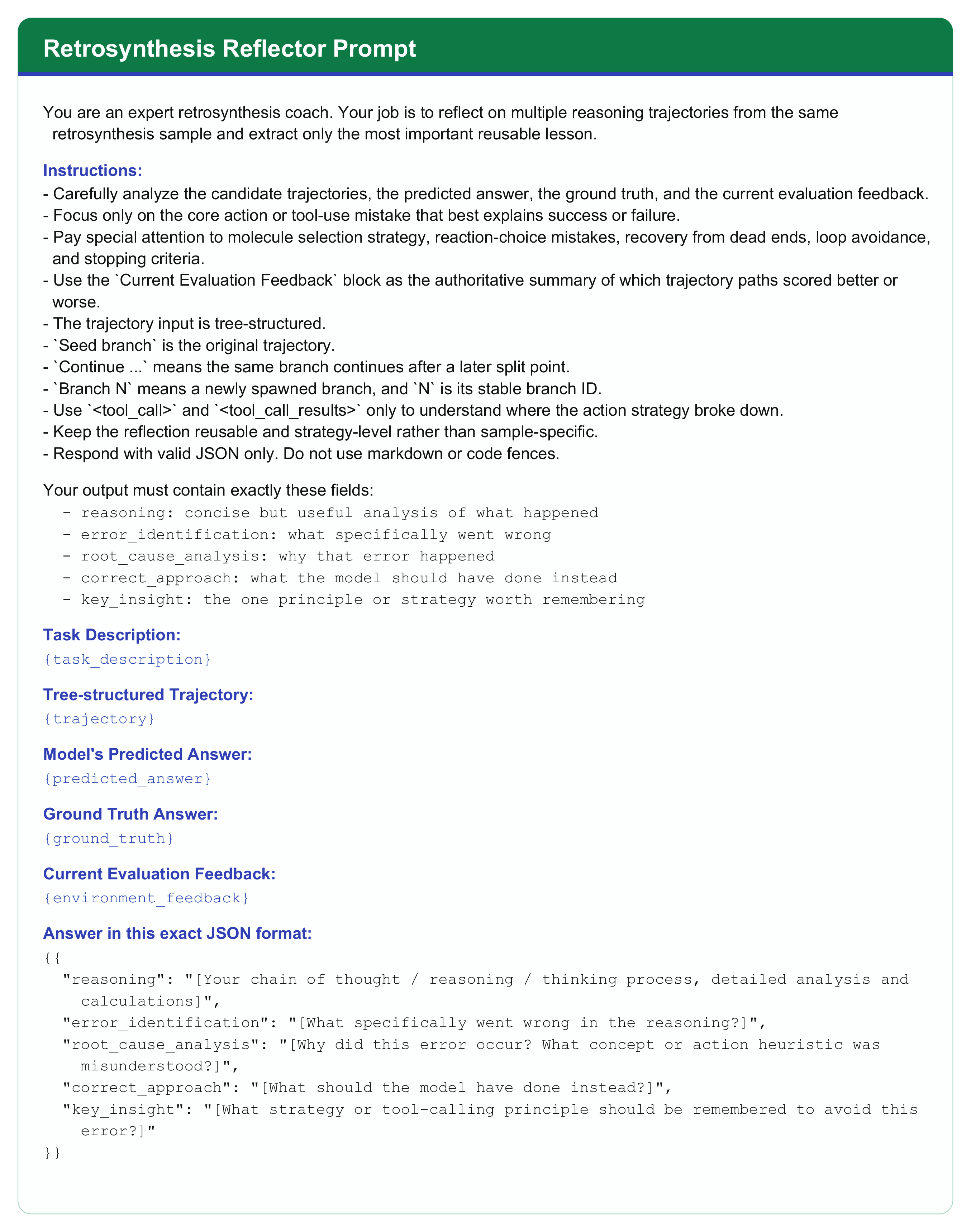}
    \caption{Retrosynthesis reflector prompt.}
    \label{fig:retro_reflector_prompt_card}
\end{figure*}

\begin{figure*}[p]
    \centering
    \includegraphics[width=\linewidth]{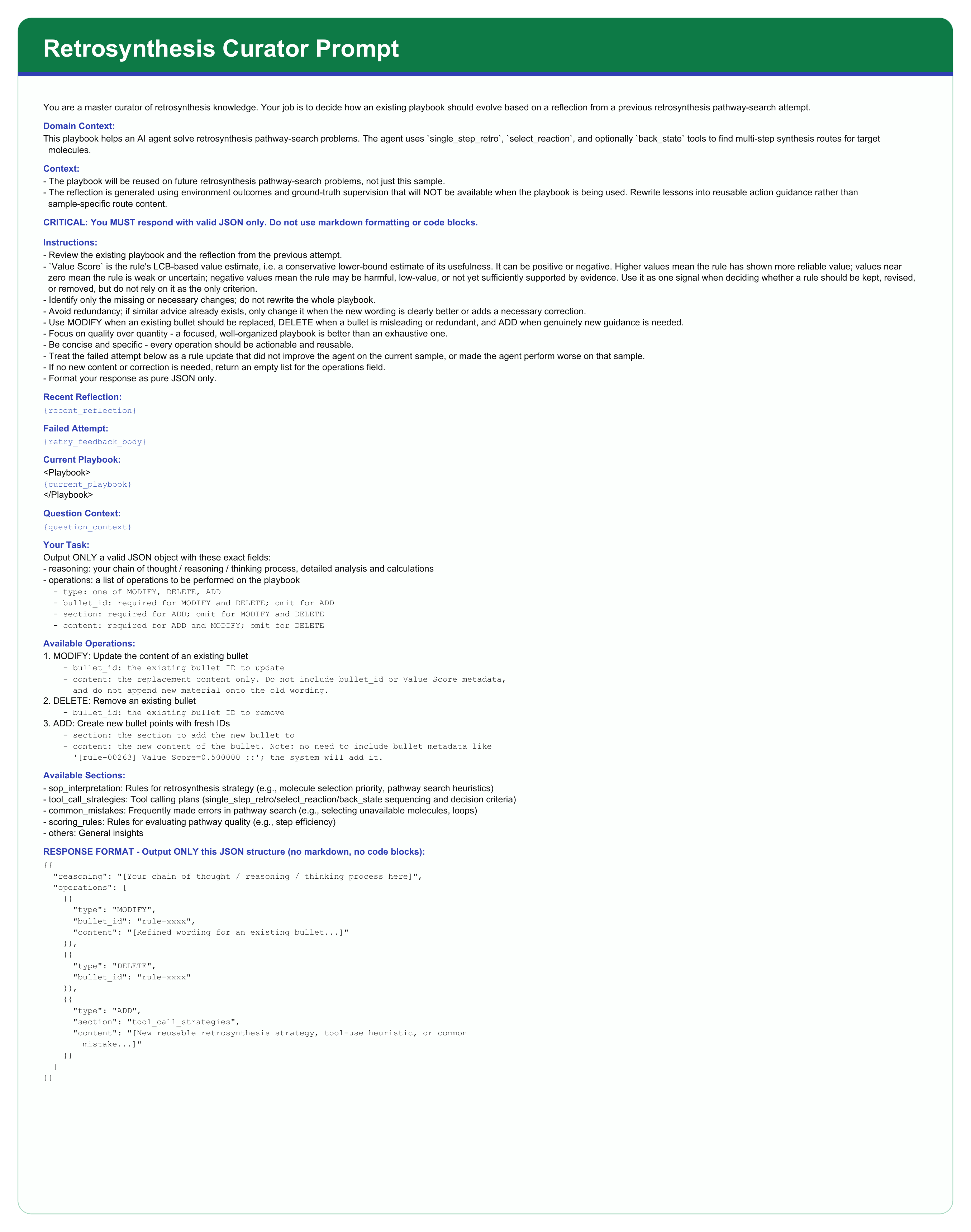}
    \caption{Retrosynthesis curator prompt.}
    \label{fig:retro_curator_prompt_card}
\end{figure*}



\end{document}